\documentclass[sigconf, nonacm]{acmart}

\usepackage{amsmath,booktabs,tabularx}
\usepackage{float,placeins,graphicx}
\usepackage{algorithm}
\usepackage[noend]{algpseudocode}

\newcommand{\method}{Fit2Mix}
\newcommand{\R}{\mathbb{R}}
\newcommand{\softmax}{\operatorname{softmax}}
\newcommand{\clip}{\operatorname{clip}}
\newcommand{\tail}{\operatorname{tail}}
\newcommand{\MAE}{\operatorname{MAE}}
\begin{document}

\title[Fit2Mix: Zero-Shot Time Series Forecasting with 2k Parameters]{Fit2Mix: Zero-Shot Time Series Forecasting with 2k Parameters}

\author{Xiang Ao}
\affiliation{%
  \institution{Institute of Computing Technology, CAS}
  \city{}
  \country{}
}

\author{Fanda Fan}
\authornote{Corresponding author: Fanda Fan (fanfanda@ict.ac.cn).}
\affiliation{%
  \institution{Institute of Computing Technology, CAS}
  \city{}
  \country{}
}

\author{Jianfeng Zhan}
\affiliation{%
  \institution{Institute of Computing Technology, CAS}
  \city{}
  \country{}
}

\begin{abstract}
Universal zero-shot time series forecasting requires a single shared model to accommodate heterogeneous sampling frequencies, lookback lengths, and forecast horizons across diverse domains. From a Bayesian statistical decision perspective, experience-driven forecasting seeks future trajectories with maximum posterior support conditioned on observed history. Existing Time Series Foundation Models (TSFMs), however, entangle both \emph{historical pattern and reliability matching} and \emph{local dynamics extrapolation} within a single high-capacity backbone, incurring substantial parameter and computational overhead. We argue that local dynamics---such as periodicity, damped trends, and short-term residuals---vary continuously across individual series and are best extrapolated on the fly from the visible lookback window, whereas reliability-matching rules that judge candidate forecasts via historical backtesting performance and sample support transfer cleanly across domains. Building on this principle, we propose \method{}, which concentrates all cross-source pretraining capacity into a compact hierarchical matching readout of only 2,430 (2.4K) shared parameters. Given a forecasting request, \method{} fits complementary local operators on the visible history to roll out full-horizon candidate trajectories, conducts multi-origin historical backtesting within the lookback window to extract dimensionless error and cycle-support features, infers posterior convex combination weights over the full horizon, and fuses short-term and long-history state banks within a volatility-bounded neighborhood. Across 125 tasks spanning the 28-task LTSF benchmark and the 97-task cross-domain GIFT-Eval benchmark, \method{} reduces shared parameter count by 3--5 orders of magnitude, requires only 57.2\,MiB of peak CPU memory at 66.8\,ms single-request latency, outperforms lightweight pretrained models and mainstream TSFMs, and matches recent 100M-scale foundation models.
\end{abstract}

\maketitle
\pagestyle{plain}
\thispagestyle{plain}

\noindent\textbf{Code:} \url{https://github.com/Oryxo/Fit2Mix}

\section{Introduction}
\label{sec:introduction}

\begin{figure}[t]
\centering
\includegraphics[width=\columnwidth]{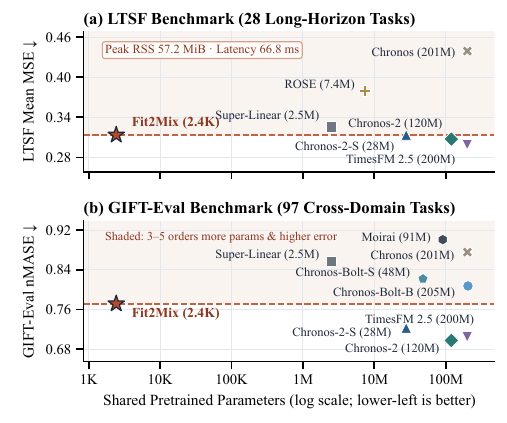}
\caption{Forecasting error versus shared pretrained parameter count on (a) LTSF and (b) GIFT-Eval (lower-left is better). With only 2.4K shared parameters (57.2\,MiB peak CPU RSS, 66.8\,ms latency), \method{} outperforms multiple 1M--200M models (shaded) and approaches 100M-scale TSFMs.}
\Description{Two-panel log-scale scatter plot comparing Fit2Mix (2.4K parameters) against lightweight and mainstream TSFMs on LTSF mean MSE and GIFT-Eval normalized MASE, highlighting 57.2 MiB memory and 66.8 ms single-request latency.}
\label{fig:intro-advantage}
\end{figure}

Time series forecasting infers future trajectories from finite historical observations. Multi-scale seasonality in power grids, local level shifts in business metrics, and high-frequency serial correlations in telemetry streams all provide predictive cues whose validity varies across series, regimes, and horizons. In universal cross-domain forecasting, a single shared system must serve requests with heterogeneous sampling frequencies, lookback lengths, and horizons. \textbf{Accurately identifying and combining the right temporal structures across diverse inputs remains a central challenge for time series management and analytics~}\cite{qiu2024tfb,aksu2024gifteval,godahewa2021monash}.

Recent Time Series Foundation Models (TSFMs) pretrain end-to-end history-to-horizon mappings across diverse corpora, including discrete token generators (Chronos~\cite{ansari2024chronos}, Chronos-Bolt~\cite{aws2024chronosbolt}), patch decoders (TimesFM~\cite{das2024decoder}), masked encoders (Moirai~\cite{woo2024moirai}), sparse MoE models (Time-MoE~\cite{shi2024timemoe}), and cross-series Chronos-2~\cite{ansari2025chronos2}.

\begin{figure}[t]
\centering
\includegraphics[width=\columnwidth]{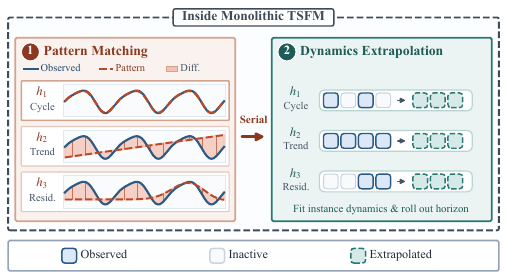}
\caption{Sequential two-step mechanistic view inside a monolithic TSFM (rounded blocks denote temporal patches). Forecasting proceeds serially from (1)~\emph{pattern matching}---comparing time-series discrepancies across distinct dynamical patterns (cycle, trend, and residual)---to (2)~\emph{dynamics extrapolation}, which rolls out future horizon trajectories.}
\Description{Single-column diagram inside a monolithic TSFM showing horizontal left-to-right serial steps: Step 1 (Pattern Matching with contrasting Cycle, Trend, and Residual time-series discrepancies) followed by Step 2 (Dynamics Extrapolation with rounded temporal-patch rollout blocks).}
\label{fig:core-idea}
\end{figure}

Existing TSFMs entangle regime matching with waveform extrapolation. Viewed through Bayesian decision theory~\cite{berger1985statistical,hoeting1999bayesian}, prior-assisted forecasting matches observed history to future hypotheses with high posterior support. Existing TSFMs, however, bind two distinct tasks into one high-capacity parameter space (Figure~\ref{fig:core-idea}):
{\settowidth{\leftmargini}{\labelitemi}\addtolength{\leftmargini}{\labelsep}%
\begin{itemize}
    \item Evaluating which evolutionary regime best matches the statistical morphology and empirical reliability of the visible history.
    \item Decoding step-by-step numerical waveform values over the future horizon.
\end{itemize}}
Because real-world cycle lengths, phases, and scales vary continuously across series, forcing a frozen shared backbone to memorize and reconstruct arbitrary local waveforms inflates model sizes to 10M--100M+ parameters, imposing steep latency and memory costs.

Classical local forecasters extrapolate dynamics cheaply, yet cannot reliably arbitrate competing structures. Classical methods---such as ARIMA, ETS, and seasonal-trend decomposition~\cite{box2015time,hyndman2008automatic,cleveland1990stl,he2023oneshotstl}---estimate instance-specific periods, trends, and AR coefficients directly on the target series. Yet any single lookback window admits multiple competing explanations: long-memory phase averages suppress noise, recent levels and damped trends~\cite{gardner1985forecasting} track level shifts, and higher-order cycle AR captures evolving waveforms only with ample cyclic repetitions. This motivates a key architectural question: \emph{can we delegate local dynamics extrapolation to on-the-fly fitting on visible history, while reserving cross-source pretraining exclusively for historical pattern and reliability matching?}

\textbf{We propose \method{} (\emph{Fit to Mix}) to decouple on-the-fly local extrapolation from pretrained reliability matching.} For each request, \method{} fits complementary local operators---local levels, damped trend, direct seasonal projections, cycle AR, multi-period phase templates, and short-term residual AR---directly on the visible lookback window to roll out full-horizon candidate trajectories, making the shared network strictly invariant to context length and horizon.

Multi-origin backtesting and a 2.4K-parameter hierarchical readout govern candidate combination. To measure empirical generalization on the target series, \method{} runs multi-origin rolling backtesting~\cite{tashman2000out,hyndman2021forecasting} inside the visible window, refitting each operator on historical prefixes to predict held-out segments. A pretrained hierarchical readout of only 2,430 (2.4K) shared parameters integrates these dimensionless backtesting errors, cycle support, and context statistics~\cite{jacobs1991adaptive} to infer full-horizon convex combination weights~\cite{bates1969combination,timmermann2006forecast}. Short-term and long-history state banks reuse the same readout parameters and fuse forecasts within a volatility-bounded neighborhood. Unlike Super-Linear~\cite{nochumsohn2026superlinear} and Time-MoE~\cite{shi2024timemoe}, \method{} offloads all recurrence weights and phase templates to per-request fitting, dedicating 100\% of pretrained capacity to transferable reliability assessment.

\method{} matches or surpasses 1M--453M models across 125 zero-shot tasks with 3--5 orders fewer parameters. Evaluated on 28 LTSF tasks and 97 heterogeneous GIFT-Eval tasks (28 dataset families; Figure~\ref{fig:intro-advantage}), 2.4K-parameter \method{} uses 3--4 orders fewer shared parameters than Super-Linear (2.5M) and ROSE (7.4M), and 4--5 orders fewer than Chronos-2-small (28M), Chronos-Bolt (48M--205M), Moirai (91M), Chronos-2 (120M), TimesFM 2.5 (200M), and Time-MoE (113M--453M). On LTSF, it cuts mean MSE/MAE over Super-Linear by 3.8\%/5.2\%, reduces mean MSE by 3.1\%--28.6\% over Time-MoE, Moirai, Timer-XL, ROSE, and Chronos/TimesFM, matches Chronos-2-small despite 11.5K$\times$ fewer parameters, and curbs long-horizon error growth at $H\in\{336,720\}$. On GIFT-Eval, \method{} achieves 0.7718 nMASE, outperforming Moirai (0.9010), Chronos (0.8758), Super-Linear (0.8568), Chronos-Bolt-small (0.8221), and Chronos-Bolt-base (0.8076).

Decoupling delivers sub-70\,ms single-threaded CPU latency, minimal memory, and verified mechanisms. Including on-the-fly fitting and multi-origin backtesting, \method{} averages 66.8\,ms per single-series request ($2.30\times$, $9.78\times$, and $33.44\times$ faster than Chronos-2-small, Chronos-2, and TimesFM 2.5) at only 57.2\,MiB peak RSS (85.38\% below Super-Linear and $>10\times$ below 100M-scale TSFMs). Ablations and mechanistic tests confirm that the readout cuts GIFT-Eval nMASE by 27.65\% over uniform weighting and 17.02\% over the backtest prior, backtest errors correlate strongly with future errors (Spearman $\rho=0.52\text{--}0.55$), and posterior periodic weights adapt smoothly to visible cycle repetitions.

Our main contributions are summarized as follows:
\begin{itemize}
 \item \textbf{A decoupled ultra-lightweight forecasting paradigm.} From a Bayesian decision perspective, we identify the parameter bottleneck caused by entangling pattern matching with waveform extrapolation in TSFMs, and propose a variable-context, variable-horizon architecture pairing on-the-fly local extrapolation with a 2,430-parameter pretrained readout.
 \item \textbf{Backtest-driven hierarchical matching and bounded dual-bank fusion.} We extract dimensionless empirical errors via multi-origin rolling backtesting within visible history, combine them with cycle-support features in a multi-expert context-gated readout, and reuse $\theta$ across short-term and long-history banks via volatility-bounded fusion.
 \item \textbf{Comprehensive accuracy, efficiency, and mechanistic evaluation.} Across 125 cross-domain tasks, we demonstrate compelling accuracy--efficiency trade-offs on single-threaded CPUs and validate each pipeline stage via ablations, paired causal backtest interventions, and controlled cycle-support experiments.
\end{itemize}

\section{Related Work}
\label{sec:related}

\subsection{Lightweight Time Series Forecasting}

Classical statistical forecasters link history to the future through explicit structural assumptions. Box--Jenkins ARIMA, automatic model selection, and exponential smoothing (ETS) estimate autoregressive, damped-trend, and seasonal smoothing parameters directly on each target series~\cite{box2015time,gardner1985forecasting,hyndman2008automatic,hyndman2021forecasting}, while STL~\cite{cleveland1990stl} and online OneShotSTL~\cite{he2023oneshotstl} leverage additive seasonal--trend--residual decomposition for streaming monitoring and extrapolation. In deep long-term time series forecasting (LTSF), simple linear and frequency-domain architectures have proven similarly competitive: LTSF-Linear shows that single-layer temporal projections capture long-range trends and periodicity~\cite{zeng2023transformers}, while FITS~\cite{xu2024fits}, SparseTSF~\cite{lin2024sparsetsf}, and MixLinear~\cite{ma2024mixlinear} exploit low-rank frequency filtering, cross-period sparse sharing, and time--frequency dual pathways to compress per-dataset models down to 1K or even 0.1K parameters. However, these lightweight neural models train dedicated weights for fixed datasets, lookback lengths, and horizons, preventing zero-shot deployment as a single frozen model. TinyTimeMixer (TTM)~\cite{ekambaram2024ttm} and Super-Linear~\cite{nochumsohn2026superlinear} enable zero-shot transfer via lightweight MLP-Mixer blocks and pretrained fixed-frequency linear experts, yet still hardcode extrapolation operators inside 1M-scale shared weight matrices. \method{} inherits the structural inductive biases of statistical and linear forecasters while solving recurrence weights and phase templates on the fly per request, eliminating fixed context windows and frequency grids.

\subsection{Time Series Foundation Models}

Universal TSFMs pretrain transferable representations over massive multi-domain corpora~\cite{qiu2024tfb,aksu2024gifteval}. Representative families include discrete token and patch-quantized generators (Chronos~\cite{ansari2024chronos}, Chronos-Bolt~\cite{aws2024chronosbolt}, and cross-series Chronos-2~\cite{ansari2025chronos2}), patch-level decoders (TimesFM~\cite{das2024decoder,google2025timesfm25} and long-context Timer-XL~\cite{liu2024timerxl}), multi-scale masked encoders (Moirai~\cite{woo2024moirai}), frequency-decoupled ROSE~\cite{wang2025rose}, and 1B-scale sparse mixture-of-experts Time-MoE~\cite{shi2024timemoe}. These architectures universally employ a single deep network (10M--1B parameters) to jointly perform cross-series pattern matching and numerical waveform generation. While DeepAR~\cite{salinas2020deepar}, Chronos, and Moirai also support probabilistic intervals via parametric likelihood heads or multi-sample rollouts, we focus on deterministic point forecasting---the foundational primitive in automated database monitoring and resource scheduling~\cite{gneiting2011making,qiu2024tfb}---to avoid distributional misspecification and multi-trajectory CPU sampling overhead, isolating the core benefit of decoupling dynamics extrapolation from reliability matching.

\subsection{Model Selection and Forecast Combination}

Combining complementary forecasters to reduce estimation variance is a classic principle in statistical decision theory and ensemble learning~\cite{bates1969combination,krogh1995ensembles,timmermann2006forecast}. In time series analytics, FFORMA trains gradient-boosted trees on global summary features to output model combination weights~\cite{monteromanso2020fforma}; Arbitrage of Forecasting Experts meta-learns expected future losses across base forecasters~\cite{cerqueira2019arbitrage}; and SimpleTS accelerates model selection in time series data management via model clustering and representation matching~\cite{yao2023simplets}. Meanwhile, adaptive mixtures of local experts~\cite{jacobs1991adaptive} and non-stationary generalization theory~\cite{kuznetsov2015learning} establish that effective gating hinges on local dynamical stability and effective sample support. Unlike static meta-learners that weight a fixed pool of offline models from macroscopic summary statistics alone, \method{} constructs complementary dynamical trajectories on the fly for every request and measures each candidate's instance-level generalization via multi-origin rolling backtesting~\cite{tashman2000out}, enabling an ultra-compact readout to jointly leverage empirical backtesting feedback and structural sample support.

\section{Preliminaries}
\label{sec:problem}

\noindent\textbf{Definition 1 (Time Series).}
A time series is a chronologically ordered sequence $x_{1:T}=[x_1,\ldots,x_T]$, where $T\in\mathbb N_+$ is the visible lookback length and $x_t\in\R^C$ denotes the observation across $C$ channels at step $t$. Following standard universal forecasting protocols~\cite{das2024decoder,nochumsohn2026superlinear}, we adopt a channel-independent (CI) formulation that forecasts multivariate series ($C>1$) in parallel across univariate channels, denoting a single-channel history as $x_{1:T}\in\R^T$. To handle missing values in real-world ingestion pipelines, we define a binary observation mask $m_{1:T}\in\{0,1\}^T$ ($m_t=1$ if observed and $0$ otherwise). Applying causal forward-filling to missing entries (with zeros prior to the first valid entry) yields a contiguous working series $\tilde x_{1:T}$, while $m_{1:T}$ restricts fitting and evaluation strictly to valid observations.

\noindent\textbf{Definition 2 (Time Series Forecasting).}
Given visible history $x_{1:T}$, observation mask $m_{1:T}$, forecast horizon $H\in\mathbb N_+$, and an optional metadata periodicity hint $p_{\mathrm{meta}}\in\mathbb N_+$ inferred from sampling frequency, point forecasting outputs a deterministic trajectory $\hat y_{1:H}=[\hat y_1,\ldots,\hat y_H]\in\R^H$ approximating the ground-truth future $y_{1:H}=x_{T+1:T+H}$. Under a point loss $\ell:\R^H\times\R^H\to\R_{\geq0}$, the Bayes-optimal point forecaster minimizes conditional expected risk~\cite{berger1985statistical,gneiting2011making}:
\begin{equation}
 \hat y^*(x_{1:T}) = \arg\min_{a\in\R^H} \mathbb E\big[\ell(a, Y_{1:H}) \mid X_{1:T}=x_{1:T}\big],
 \label{eq:forecast-decision}
\end{equation}
where squared error yields the conditional mean and absolute error yields step-wise conditional medians~\cite{gneiting2011making,hyndman2021forecasting}.

\noindent\textbf{Definition 3 (Lookback Window).}
Given a context cap $L\in\mathbb N_+$ and effective window length $n_L=\min(T,L)$, the tail truncation operator $\tail_L$ extracts the most recent segment:
\begin{equation}
 (x^{(L)},m^{(L)}) = \tail_L(x_{1:T},m_{1:T}) = (x_{T-n_L+1:T},\,m_{T-n_L+1:T}).
 \label{eq:history-window}
\end{equation}
In classical structural time series analysis~\cite{cleveland1990stl,box2015time,hyndman2021forecasting}, predictable dynamics within a local window admit an additive decomposition into trend, seasonal, and short-term residual components:
\begin{equation}
 \tilde x_t^{(L)} = \tau_t + s_t + r_t, \qquad s_{t+p} \approx s_t,
 \label{eq:local-dynamics}
\end{equation}
where $\tau_t$ captures local level and slowly varying trend, $s_t$ captures cyclic evolution of period $p$, and $r_t$ captures short-range autocorrelated residuals. Amplitude scales, dominant periods, and recurrence coefficients vary dynamically across series and time.

\noindent\textbf{Definition 4 (Pretraining).}
Let $\mathcal D_{\mathrm{src}}=\{(x_i,y_i)\}_{i=1}^N$ be a multi-domain source corpus spanning diverse physical systems and sampling rates. Cross-source pretraining optimizes globally shared parameters $\Theta$ on $\mathcal D_{\mathrm{src}}$ to acquire transferable forecasting rules. During zero-shot inference~\cite{ansari2024chronos,aksu2024gifteval}, $\Theta$ remains strictly frozen: given a query $(x_{1:T},m_{1:T},H)$ from an unseen target domain, the system produces $\hat y_{1:H}$ solely from the query's visible history without accessing target-domain training splits or performing gradient updates.

\section{Revisiting Time Series Forecasting}
\label{sec:core-idea}

Pretrained time series models aim to distill prior knowledge from multi-domain corpora into accurate forecasts on unseen series; yet existing literature rarely formalizes \emph{what} transferable knowledge global shared parameters ought to encode. Grounded in Bayesian decision theory and Bayesian model averaging~\cite{berger1985statistical,hoeting1999bayesian}, we marginalize the predictive distribution over latent dynamical mechanisms to expose a fundamental dichotomy between \emph{historical pattern and reliability matching} and \emph{local dynamics extrapolation}, diagnose the capacity bottleneck caused by entangling both in end-to-end TSFMs, and establish \method{}'s orthogonal decoupling principle.

\subsection{Bayesian View of Time Series Forecasting}

Given finite observations $x_{1:T}$ and prior corpus $\mathcal D_{\mathrm{src}}$, suppose the series is governed by latent local dynamical mechanisms or hypotheses $h\in\mathcal H$ (e.g., seasonal cycles of specific periods, damped-slope trends, or short-memory autoregressions). Marginalizing over the hypothesis space $\mathcal H$ decomposes the posterior predictive distribution into two distinct factors~\cite{hoeting1999bayesian}:
\begin{equation}
\begin{aligned}
 p(y_{1:H}&\mid x_{1:T},\mathcal D_{\mathrm{src}})\\
 &= \int_{\mathcal H}
 \underbrace{p(y_{1:H}\mid x_{1:T},h)}_{\text{Dynamics Extrapolation}}
 \cdot
 \underbrace{p(h\mid x_{1:T},\mathcal D_{\mathrm{src}})}_{\text{Pattern \& Reliability Matching}}
 \,\mathrm{d}h.
\end{aligned}
 \label{eq:bayesian-decomposition}
\end{equation}
Under squared-error Bayes risk minimization in Eq.~\eqref{eq:forecast-decision}~\cite{berger1985statistical,gneiting2011making}, the optimal point forecast is the posterior-weighted expectation across latent dynamical mechanisms:
\begin{equation}
\begin{aligned}
 \hat y^*(x_{1:T})
 &= \mathbb E[Y_{1:H}\mid x_{1:T},\mathcal D_{\mathrm{src}}]\\
 &= \int_{\mathcal H} \mathbb E[Y_{1:H}\mid x_{1:T},h]\,p(h\mid x_{1:T},\mathcal D_{\mathrm{src}})\,\mathrm{d}h.
\end{aligned}
 \label{eq:bayesian-expectation}
\end{equation}

As illustrated in Figure~\ref{fig:core-idea}, Eqs.~\eqref{eq:bayesian-decomposition}--\eqref{eq:bayesian-expectation} reveal that experience-driven forecasting naturally comprises two qualitatively different subtasks:
\begin{enumerate}
 \item \textbf{Historical Pattern and Reliability Matching} ($p(h\mid x_{1:T},\mathcal D_{\mathrm{src}})$): leveraging cross-source statistical criteria to evaluate which dynamical hypotheses best match the observed morphology, cyclic repetition support, and historical backtesting stability of $x_{1:T}$, thereby determining credible posterior weights;
 \item \textbf{Local Dynamics Extrapolation} ($\mathbb E[Y_{1:H}\mid x_{1:T},h]$): conditioned on a structural hypothesis $h$, anchoring to the target series' instance-specific baseline level, phase offset, and local recurrence coefficients to roll out continuous $H$-step numerical trajectories.
\end{enumerate}

\subsection{The Coupling Bottleneck in Foundation Models}

Contrasted against Figure~\ref{fig:core-idea}, mainstream TSFMs parameterize a monolithic end-to-end mapping $\hat y_{1:H}=F_\Theta(x_{1:T})$, forcing a single frozen weight set $\Theta$ to shoulder both responsibilities simultaneously: (i)~self-attention or MoE layers must retrieve which periodic, trend, or impulse regimes in latent space match the input context, while (ii)~output projection heads must decode latent states into exact numerical waveforms at arbitrary period lengths, phase offsets, and amplitude scales.

In cross-domain zero-shot settings, this coupling creates severe parameter redundancy. Local dynamical parameters in physical and operational systems vary continuously: even when two series obey the exact same ``multi-periodicity plus short-term AR'' law, any shift in sampling rate, dominant period, or recent slope forces an end-to-end network to store vast banks of fine-grained waveform bases and projection matrices inside $\Theta$. Consequently, the vast majority of shared parameters are spent memorizing local recurrence coefficients that could instead be solved in closed form directly from hundreds or thousands of visible historical points.

\subsection{Decoupled Forecasting}

To eliminate this bottleneck, we align our architecture directly with the mechanistic boundary in Figure~\ref{fig:core-idea}: \textbf{we delegate series-specific local dynamics extrapolation to on-the-fly fitting on visible history, and dedicate an ultra-compact pretrained network exclusively to cross-series pattern and reliability matching}. Specifically, we discretize $\mathcal H$ via a complementary catalog of structural extrapolation specifications $\mathcal C=\{\mathcal C_1,\ldots,\mathcal C_S\}$~\cite{bates1969combination,timmermann2006forecast}, turning Eq.~\eqref{eq:bayesian-expectation} into a two-stage factorization:
\begin{equation}
 \begin{aligned}
  z_s &= f_s\big(x_{1:T};\,\hat\beta_s(x_{1:T}),\,H\big) \approx \mathbb E[Y_{1:H}\mid x_{1:T},h_s], \\
  w_s &= g_\theta\big(E(x_{1:T},Z,H)\big)_s \approx p(h_s\mid x_{1:T},\mathcal D_{\mathrm{src}}), \\
  \hat y &= Zw = \sum_{s=1}^S w_s z_s, \qquad w\in\Delta_S,
 \end{aligned}
 \label{eq:fit-mix-factorization}
\end{equation}
where $\hat\beta_s(x_{1:T})$ denotes instance-level dynamical parameters fitted on the fly from visible history, $Z=[z_1,\ldots,z_S]\in\R^{H\times S}$ stacks the resulting $H$-step candidate trajectories, $\Delta_S=\{w\in\R_{\geq0}^S:\mathbf1^\top w=1\}$ is the probability simplex, and $E(x_{1:T},Z,H)$ summarizes dimensionless empirical errors, cyclic repetition support, and context statistics extracted via multi-origin historical backtesting.

Under this division of labor, series-specific periods, phase templates, and autoregressive weights $\hat\beta_s$ are computed at inference time via closed-form statistics or small normal equations, consuming \emph{zero} cross-series shared parameters. Meanwhile, reliability descriptors $E$---such as backtesting errors at earlier origins, visible cycle counts, and effective degrees of freedom---are naturally scale- and period-invariant, allowing cross-source pretraining to accurately infer posterior combination weights using a tiny readout $g_\theta$.

\section{Fit2Mix}
\label{sec:method}

\method{} instantiates the Bayesian decoupling principle of Section~\ref{sec:core-idea} as an executable end-to-end universal forecasting pipeline: lightweight statistical and linear operators perform local dynamics extrapolation on the fly from visible history, while a cross-source pretrained hierarchical readout fuses multi-origin historical backtesting signals with structural sample support for reliability matching.

\subsection{Overview}
\label{sec:design-goals}
\label{sec:overview}
\label{sec:architecture}

\begin{figure}[t]
\centering
\includegraphics[width=\columnwidth]{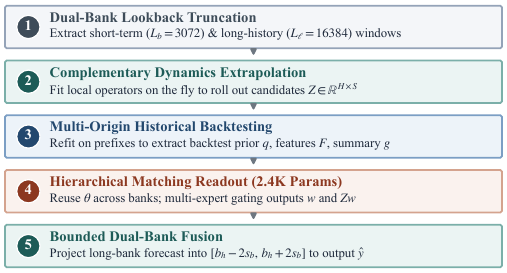}
\caption{Single-request execution pipeline of \method{}. Local dynamical parameters, candidate trajectories, and backtesting features are computed on the fly per query; cross-source pretraining optimizes only the 2.4K shared readout $\theta$.}
\Description{Five-step vertical flowchart: Dual-Bank Lookback Truncation, Complementary Dynamics Extrapolation, Multi-Origin Historical Backtesting, Hierarchical Matching Readout (2.4K Params), and Bounded Dual-Bank Fusion.}
\label{fig:overview}
\end{figure}

Given visible history $x_{1:T}$, mask $m_{1:T}$, target horizon $H$, and optional periodicity hint $p_{\mathrm{meta}}$, Figure~\ref{fig:overview} summarizes the single-request execution flow of \method{}.

To balance rapid adaptation to recent level shifts against deep cyclic repetition support for low-frequency seasonality, \method{} maintains two parallel state banks---a \emph{short-term state bank} ($k=b$) and a \emph{long-history state bank} ($k=\ell$)---by truncating the tail of the input series:
\begin{equation}
 (x^{(k)},m^{(k)})=\tail_{L_k}(x_{1:T},m_{1:T}),
 \quad L_b=3072,\ L_\ell=16384.
 \label{eq:bank-input}
\end{equation}
When $T$ is shorter than the cap (or an evaluation protocol enforces a uniform lookback limit), both banks naturally consume all available observations. Within each bank (with effective length $n$), \method{} applies causal forward-filling to obtain $\tilde x$, generates $S\leq34$ complementary candidate trajectories $Z\in\R^{H\times S}$, and conducts multi-origin rolling backtesting inside the window to extract a reliability feature matrix $F\in\R^{S\times23}$, context summary $g\in\R^8$, and backtest prior $q\in\Delta_S$. The shared hierarchical readout maps $(q,F,g)$ to full-horizon convex weights $w\in\Delta_S$ and bank forecast $Zw$, after which both banks are fused within a bounded neighborhood to emit $\hat y_{1:H}$.

\subsection{Local Dynamics Extrapolation}
\label{sec:states}
\label{sec:appendix-states}

For each structural specification $\mathcal C_s$, a local operator estimates instance parameters $\beta_s$ on $(\tilde x,m)$ and rolls out an $H$-step trajectory:
\begin{equation}
 \beta_s=\operatorname{Fit}_{\mathcal C_s}(\tilde x,m),\qquad
 z_{1:H,s}=\operatorname{Forecast}_{\mathcal C_s}(\beta_s,\tilde x,H).
 \label{eq:local-state}
\end{equation}

\begin{table}[t]
\centering\small
\caption{Candidate catalog per state bank ($M\leq2$ base periods; $10+12M\leq34$ trajectories total).}
\label{tab:states}
\begin{tabularx}{\linewidth}{@{}Xr@{}}
\toprule
Local Dynamics Extrapolation Operator & Count \\
\midrule
Local levels (last value, multi-scale mean/median) & 7 \\
Local damped trend & 1 \\
Direct seasonal (repeat, 4/16/64-cycle mean, decayed) & $6M$ \\
Cycle-AR (orders 8/29: free, sum-to-1, boundary-adj.) & $6M$ \\
Multi-period phase template + residual AR8 & 1 \\
Short-term step-wise residual AR8 & 1 \\
\bottomrule
\end{tabularx}
\end{table}

\begin{figure}[t]
\centering
\includegraphics[width=\columnwidth]{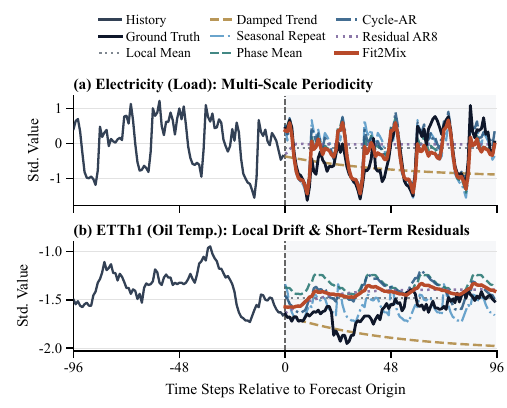}
\caption{Complementary candidate trajectories and \method{} combinations on real series: (a) on periodic Electricity load, phase means and Cycle-AR capture multi-peak waveforms; (b) on drift-dominated ETTh1 oil temperature, local means and residual AR8 suppress spurious oscillations.}
\Description{Two-panel plot on Electricity and ETTh1 showing diverse candidate trajectories and Fit2Mix convex combinations closely tracking ground truth.}
\label{fig:real-candidates}
\end{figure}

Heterogeneous series exhibit diverse bias--variance trade-offs across regimes that no single dynamical assumption can span. We design the candidate catalog in Table~\ref{tab:states} to achieve complementarity along three orthogonal axes: (i)~\textbf{periodic vs.\ non-periodic dynamics}: local levels and damped trends anchor recent baselines and slopes under regime shifts or random walks, whereas seasonal, Cycle-AR, and phase-template operators model cross-cycle regularities; (ii)~\textbf{memory depth vs.\ parametric complexity}: single-cycle repeats and phase means act as zero- or low-degree-of-freedom estimators that curb variance under short noisy histories, whereas 8th- and 29th-order Cycle-AR models learn cross-cycle linear recurrences to track amplitude modulation when ample cycles exist; and (iii)~\textbf{long-range profile vs.\ high-frequency serial correlation}: multi-period phase templates extract composite harmonics while short-term residual AR8 compensates for step-wise serial correlation (Figure~\ref{fig:real-candidates}).

\noindent\textbf{Spectral Period Discovery.}~To ensure identical candidate semantics between full-window forecasting and historical backtesting, base periods are discovered on the prefix preceding the earliest backtest origin (length $c$, with $c=n$ if no origin exists). Setting the upper bound to $\max(1,\min(512,\lfloor c/2\rfloor))$ guarantees at least 2 complete cycles in the prefix. If $p_{\mathrm{meta}}$ falls within this bound, it is prioritized; remaining slots are extracted from up to the last 2,048 prefix points via discrete Fourier power spectra after removing an affine trend and applying a Hann window to suppress spectral leakage~\cite{harris1978use}. Candidate periods are rounded from the top 8 spectral peaks subject to a minimum relative spacing of $5\%$ (and $\geq1$ step), retaining up to $M\leq2$ base periods per bank.

\noindent\textbf{Local Level Extrapolation.}~Seven constant trajectories provide robust level anchors after regime shifts, taking the terminal value $\tilde x_n$ alongside arithmetic means and sample medians over trailing windows $w_s\in\{8,32,128\}$:
\begin{equation}
 z_{h,s}=\operatorname{Agg}_s\!\big(\tilde x_{\max(1,n-w_s+1):n}\big),
 \quad h=1,\ldots,H,
 \label{eq:level-summary}
\end{equation}
where multi-scale windows span immediate levels to smoothed baselines and medians resist trailing spikes.

\noindent\textbf{Damped Trend Extrapolation.}~Following classical damped-trend forecasting~\cite{gardner1985forecasting}, we capture recent monotonic drift without runaway long-horizon divergence. Using two adjacent trailing sub-windows of length $w=\min(32,\lfloor n/2\rfloor)$, we estimate local slope $d$ as the difference between their means divided by $w$ ($d=0$ if $w\leq1$), accumulating with damping factor $0.98$:
\begin{equation}
 z_{h,s}=\tilde x_n + d\sum_{j=0}^{h-1}0.98^j,
 \quad h=1,\ldots,H.
 \label{eq:damped-trend}
\end{equation}

\noindent\textbf{Direct Seasonal Extrapolation.}~Given base period $p$ and within-cycle phase offset $\psi_p(h)=1+((h-1)\bmod p)$, direct seasonal operators map same-phase history without matrix inversion across three variants: (i)~single-cycle seasonal repeat; (ii)~multi-cycle phase mean over the most recent $J_s=\min(J,\lfloor n/p\rfloor)$ cycles for $J\in\{4,16,64\}$:
\begin{equation}
 z_{h,s}^{\mathrm{rep}}=\tilde x_{n-p+\psi_p(h)},\qquad
 z_{h,s}^{\mathrm{mean}}=\frac{1}{J_s}\sum_{j=1}^{J_s}\tilde x_{n-jp+\psi_p(h)};
 \label{eq:direct-extrap}
\end{equation}
and (iii)~exponentially decayed cycle recurrence with memory scales $M_s\in\{2,8\}$ and effective order $K_s=\min(2M_s,\lfloor n/p\rfloor)$, weighting lag-$j$ cycles proportional to $\exp[-(j-1)/M_s]$.

\noindent\textbf{Cycle Autoregression (Cycle-AR).}~Cycle-AR estimates cross-cycle linear recurrences across same-phase observations~\cite{box2015time}. With observed mean $\mu$ and standard deviation $\sigma$ (floored at $10^{-4}$), trajectories roll forward at stride $p$:
\begin{equation}
 z_{h,s}=\mu+\sum_{j=1}^{q}a_{s,j}(\bar x_{n+h-jp}-\mu),
 \label{eq:cycle-forward}
\end{equation}
where $\bar x_t=\tilde x_t$ for $t\leq n$ and recursively uses generated forecasts for $t>n$. Nominal orders $q_0\in\{8,29\}$ adapt to lookback length via $q=\min(q_0,\max(1,\lfloor(n-8)/(p+1)\rfloor))$. Using standardized same-phase lags $X_{t,j}=(\tilde x_{t-jp}-\mu)/\sigma$ and observed targets $y_t=(x_t-\mu)/\sigma$ at $m_t=1$ (uniformly subsampling at most 2,048 rows), we solve a prior-centered ridge regression~\cite{hoerl1970ridge} shrunk toward the single-cycle repeat vector $e_1=(1,0,\ldots,0)^\top$:
\begin{equation}
\begin{aligned}
 a_s&=\arg\min_{a\in\R^q}\|Xa-y\|_2^2+\lambda\|a-e_1\|_2^2,\\
 \lambda&=0.01\max\!\left(\frac{\operatorname{tr}(X^\top X)}{q},10^{-12}\right),
\end{aligned}
 \label{eq:local-fit}
\end{equation}
ensuring graceful fallback to seasonal repetition under scarce support. With $B=X^\top X+\lambda I$ and $c_X=X^\top y+\lambda e_1$, the unconstrained solution is $a_0=B^{-1}c_X$, while Lagrange multipliers yield the level-preserving sum-to-one ($\mathbf1^\top a=1$) solution:
\begin{equation}
 a=a_0-\nu B^{-1}\mathbf1,\qquad
 \nu=\frac{\mathbf1^\top a_0-1}{\mathbf1^\top B^{-1}\mathbf1}.
 \label{eq:sum-one-fit}
\end{equation}
Characteristic polynomial roots are checked for stability ($\ell_1$ norm $\leq30$; root modulus $\leq1+10^{-8}$ for free and non-unit modulus $\leq1-10^{-8}$ for sum-to-one, radially shrinking roots above $0.995$ when exceeded and falling back to $e_1$ if valid rows $<\max(8,q+2)$). A boundary-adjusted variant adds $d_p\exp[-h/(3p)]$ to the free rollout (where $d_p$ is the gap between the last valid observation and the mean of the $q$ most recent same-phase points) to smooth horizon transitions.

\noindent\textbf{Multi-Period Phase Templates.}~To capture composite diurnal and weekly harmonics~\cite{cleveland1990stl}, we form the harmonic set:
\begin{equation}
 \mathcal P_\phi=\{p_{\mathrm{meta}},\,2p_{\mathrm{meta}},\,7p_{\mathrm{meta}}\}\cap[2,\min(2048,\lfloor c/2\rfloor)].
 \label{eq:phase-periods}
\end{equation}
Indexing history relative to the forecast origin ($t=-n+1,\ldots,0$), we fit an additive template $f_t^{\mathrm{phase}}=c_0+\sum_{p\in\mathcal P_\phi}u_{p,t\bmod p}$ via 2 rounds of cyclic backfitting from shortest to longest period. In the short-term bank, given current residual $r_t$, each phase bin updates via zero-shrunk centered means:
\begin{equation}
 v_{p,j}=\frac{\sum_{t:m_t=1,\,t\bmod p=j}r_t}{N_{p,j}+2},\qquad
 u_{p,j}=v_{p,j}-\frac{1}{p}\sum_{k=0}^{p-1}v_{p,k},
 \label{eq:phase-update}
\end{equation}
where $N_{p,j}$ counts valid observations in phase $j$. The long-history bank replaces means with robust medians (augmenting each phase's residual set with 2 zeros before taking the median and centering) to resist outlier segments across 10K+ steps.

\noindent\textbf{Short-Term Residual Autoregression.}~Two candidates model high-frequency local dynamics: (i)~step-wise AR fitted directly after subtracting the trailing 128-step mean, and (ii)~residual AR fitted on $x_t-f_t^{\mathrm{phase}}$ and added back to extrapolated phase templates:
\begin{equation}
 z_{h,s}=f_h^{\mathrm{phase}}+\hat r_h,
 \quad h=1,\ldots,H.
 \label{eq:phase-forward}
\end{equation}
Both fit on the trailing $n_r\leq512$ steps with effective order $q_r=\min(8,\allowbreak\max(1,\lfloor(n_r-8)/2\rfloor))$ via zero-centered ridge regression~\cite{hoerl1970ridge} with penalty $0.1\max(\operatorname{tr}(X^\top X)/q_r,\allowbreak 10^{-8})$ (falling back to AR(1) clipped to $[-0.98,0.98]$ if unstable). All fitted AR trajectories are symmetrically clipped around the recent median within $30\times$ the seasonal-difference MAD scale.

\begin{figure*}[t]
\centering
\includegraphics[width=\textwidth]{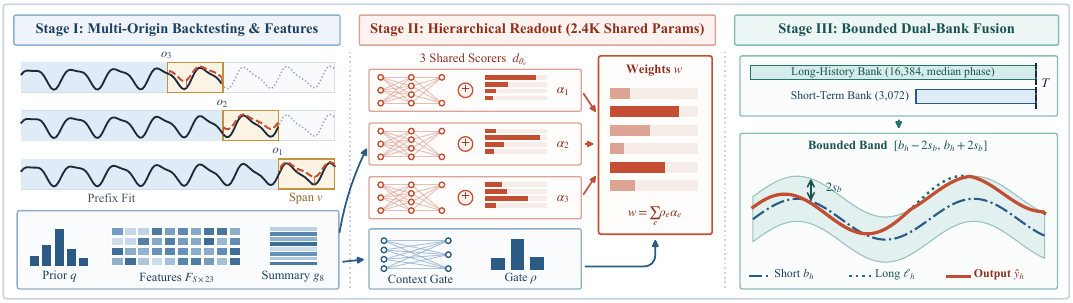}
\caption{Unified architecture for Historical Pattern and Reliability Matching (Section~\ref{sec:replay}). \method{} runs multi-origin rolling backtesting within visible history to extract prior $q$, reliability features $F$, and summary $g$ (Stage I); infers posterior weights $w$ via 3 shared scorers and a context gate totaling 2.4K parameters (Stage II); and reuses $\theta$ across short-term and long-history banks via orthogonal projection onto $[b_h-2s_b,b_h+2s_b]$ (Stage III).}
\Description{Three-stage horizontal pipeline diagram showing Stage I Multi-Origin Backtesting & Features, Stage II Hierarchical Readout (2.4K Shared Params), and Stage III Bounded Dual-Bank Fusion.}
\label{fig:replay-readout-bank}
\end{figure*}

\subsection{Historical Pattern and Reliability Matching}
\label{sec:replay}
\label{sec:weights}
\label{sec:context}
\label{sec:appendix-readout}
\label{sec:appendix-combination}

In-sample fit residuals are not directly comparable across operators with differing degrees of freedom; forecast quality depends on out-of-sample generalization and sample support. As depicted in Figure~\ref{fig:replay-readout-bank}, \method{} unifies multi-origin historical backtesting, a hierarchical matching readout, and bounded dual-bank fusion using only 2,430 shared parameters.

\noindent\textbf{Multi-Origin Historical Backtesting.}~Following rolling-origin evaluation principles~\cite{tashman2000out,hyndman2021forecasting}, we set backtest span $v$ and up to 3 equispaced historical origins $\mathcal O$:
\begin{equation}
\begin{aligned}
 v&=\min\big(H,\,128,\,\max(1,\lfloor n/5\rfloor)\big),\\
 \mathcal O&=\{n-jv:j=1,2,3,\ n-jv\geq8\}.
\end{aligned}
 \label{eq:replay-origins}
\end{equation}
At each origin $o\in\mathcal O$, all candidate operators are refitted strictly on prefix $\tilde x_{1:o}$ and rolled out for $v$ steps to yield $\hat x_{o+1:o+v}^{(o,s)}$. Letting $N_o=\sum_{h=1}^v m_{o+h}$ and $\mathcal J=\{o\in\mathcal O:N_o\geq1\}$, with prefix scale $a_o$ (prefix observed std floored by $10^{-5}|\text{mean}|$ and $10^{-4}$), the normalized backtesting error is:
\begin{equation}
 e_{o,s}=\frac{1}{a_oN_o}\sum_{h=1}^v m_{o+h}\big|\hat x_{o+h}^{(o,s)}-x_{o+h}\big|.
 \label{eq:replay-error}
\end{equation}
To factor out local volatility variations across origins, we compute per-origin log-error regret relative to the best candidate and average across $\mathcal J$:
\begin{equation}
 r_{o,s}=\log(e_{o,s}+0.05)-\min_{1\leq j\leq S}\log(e_{o,j}+0.05),\qquad
 R_s=\frac{1}{|\mathcal J|}\sum_{o\in\mathcal J}r_{o,s},
 \label{eq:relative-error}
\end{equation}
forming a smoothed backtest prior $q\in\Delta_S$ (defaulting to last-value if $\mathcal J=\emptyset$):
\begin{equation}
 q_s=0.95\,\softmax_s(-R)+0.05/S.
 \label{eq:prior}
\end{equation}

\noindent\textbf{Multi-Dimensional Reliability Features.}~Identical backtesting errors carry very different reliability depending on sample support: a phase average verified across 10+ cycles is far more trustworthy than a high-order AR fitted on 2 cycles~\cite{kuznetsov2015learning}. We extract a 23-dimensional dimensionless feature vector $f_s\in\R^{23}$ per candidate. With window scale $a_n$, global mean/std $\mu_f,\sigma_f$, and trailing 32-step mean $\mu_r$, lag-$p$ consistency is defined as:
\begin{equation}
\begin{aligned}
 D_p&=\operatorname{mean}_{t=p+1:n}|\tilde x_t-\tilde x_{t-p}|,\\
 A(p)&=\exp\!\left[-\min\!\left(\frac{D_p}{\max(\sigma_f,a_n)},50\right)\right].
\end{aligned}
 \label{eq:period-stability}
\end{equation}
Denoting candidate period $p_s$ and memory scale $M_s$, the 15 continuous features are:
\begin{equation}
\begin{aligned}
 f_{s,1}&=\operatorname{mean}_{o\in\mathcal J}\log(1+e_{o,s}), & f_{s,2}&=R_s,\\
 f_{s,3}&=\operatorname{std}_{o\in\mathcal J}r_{o,s}, & f_{s,4}&=\frac{\sum_{o\in\mathcal J}N_o}{\max(1,|\mathcal O|v)},\\
 f_{s,5}&=\frac{\log(1+p_s)}{\log2049}, & f_{s,6}&=\frac{\log(1+M_s)}{\log65},\\
 f_{s,7}&=\min\!\left(\frac{n}{\max(1,p_sM_s)},1\right), & f_{s,8}&=A(p_s),\\
 f_{s,9}&=\frac{\log(1+H/p_s)}{\log2049}, & f_{s,10}&=1-\frac1n\sum_{t=1}^n m_t,\\
 f_{s,11}&=\frac{\log(1+n)}{\log16385}, & f_{s,12}&=\frac{\mu_r-\mu_f}{a_n},\\
 f_{s,13}&=\frac{\operatorname{std}(\Delta\tilde x)}{\max(\sigma_f,a_n)}, & f_{s,14}&=\frac{\operatorname{mean}_h z_{h,s}-\mu_r}{a_n},\\
 f_{s,15}&=\frac{\operatorname{std}_h z_{h,s}}{a_n}, & &
\end{aligned}
 \label{eq:feature-definition}
\end{equation}
capturing backtesting error and cross-origin dispersion ($f_{s,1:4}$), period length, memory span, cycle-support saturation, lag consistency, and relative horizon ($f_{s,5:9}$), missingness, length, level shift, and first-difference stationarity ($f_{s,10:13}$), and forecast level/amplitude ($f_{s,14:15}$), followed by an 8-dim one-hot operator family indicator ($f_{s,16:23}$). Clipping to $[-10,10]$ yields $\bar f_s$. Because weights act on fixed 23-dim features and an 8-dim context summary, $\theta$ generalizes seamlessly to arbitrary $S$, $T$, and $H$.

\noindent\textbf{Multi-Expert Candidate Scoring.}~Inspired by adaptive mixtures of local experts~\cite{jacobs1991adaptive}, the inner readout uses 3 parallel scorers ($e\in\{1,2,3\}$) combining log-prior trust $\lambda_e$ with a 2-layer $\tanh$ MLP correction ($\varepsilon=10^{-12}$):
\begin{equation}
 u_{e,s}=\lambda_e\log\max(q_s,\varepsilon)+d_{\theta_e}(f_s),
 \quad \lambda_e=\exp\big(\clip(\eta_e,-4.6,2.3)\big),
 \label{eq:scores}
\end{equation}
\begin{equation}
 h_{e,s}=\tanh(W_e\bar f_s+b_e),\qquad
 d_{\theta_e}(f_s)=3\tanh(v_e^\top h_{e,s}),
 \label{eq:scorer-output}
\end{equation}
with $W_e\in\R^{32\times23}$ and $b_e,v_e\in\R^{32}$, normalized across candidates via $\alpha_{e,s}=\exp(u_{e,s})/\sum_{j=1}^S\exp(u_{e,j})$.

\noindent\textbf{Context-Aware Outer Gating.}~For cyclic candidates ($p_s\geq1.5$), we measure periodic gain over unit-lag consistency:
\begin{equation}
 \gamma_s=\clip\!\left(\frac{A(p_s)-A(1)}{0.25},0,1\right)\min\!\left(\frac{n}{4p_s},1\right).
 \label{eq:period-gain}
\end{equation}
With $s^\star=\arg\max_s\gamma_s$, peak periodic gain $a=\gamma_{s^\star}$, and short-series indicator $u=1/(1+n/128)$, we form the 8-dim context summary $g=[f_{s,11},\allowbreak f_{s,10},\allowbreak \clip(f_{s,12}/5,-1,1),\allowbreak \clip(f_{s,13}/2,0,1),\allowbreak f_{s^\star,5},\allowbreak A(p_{s^\star}),\allowbreak a,u]^\top\in\R^8$. A 3-way structural prior $\pi(g)=\operatorname{Normalize}(0.1+2[u,a,(1-u)(1-a)]^\top)$ biases the 3 scorers toward short-history, strongly periodic, and general mixed regimes, refined by $A\in\R^{3\times8},c_g\in\R^3$:
\begin{equation}
 \rho=\softmax\!\big(\log\pi(g)+2\tanh(Ag+c_g)\big)\in\Delta_3.
 \label{eq:gate}
\end{equation}

\noindent\textbf{Full-Horizon Convex Combination.}~Mixing outer gate $\rho$ and inner distributions $\alpha$ yields full-horizon posterior weights $w\in\Delta_S$ and single-bank forecast:
\begin{equation}
 w_s=\sum_{e=1}^{3}\rho_e\alpha_{e,s},\qquad
 \hat y_h^{\mathrm{bank}}=\sum_{s=1}^{S}w_s z_{h,s},\quad h=1,\ldots,H.
 \label{eq:bank}
\end{equation}
Sharing $w$ across all $H$ steps preserves waveform continuity and phase coherence while conditioning on $H$ through $v$ and $f_{s,9}$. By the ensemble ambiguity decomposition~\cite{krogh1995ensembles,timmermann2006forecast}, with step-wise errors $\delta_{h,s}=z_{h,s}-y_h$ and combined error $\bar\delta_h=\sum_s w_s\delta_{h,s}$:
\begin{equation}
 \bar\delta_h^2 = \sum_{s=1}^S w_s\delta_{h,s}^2 - \sum_{s=1}^S w_s(\delta_{h,s}-\bar\delta_h)^2 \leq \sum_{s=1}^S w_s\delta_{h,s}^2,
 \label{eq:combination-error}
\end{equation}
where candidate diversity (second term) strictly reduces squared error below individual selection. Total shared parameters across all 3 scorers and the outer gate equal:
\begin{equation}
 |\theta| = 3\times(23\times32+32+32+1)+(3\times8+3) = 2430.
 \label{eq:parameter-count}
\end{equation}

\noindent\textbf{Bounded Dual-Bank Fusion.}~Both the short-term bank ($L_b=3072$) and long-history bank ($L_\ell=16384$) run independent extrapolation and backtesting while reusing $\theta$ to produce $b_h=\hat y_h^{(b)}$ and $\ell_h=\hat y_h^{(\ell)}$. Long windows supply rich cycle repetitions for slow seasonality and high-order Cycle-AR, whereas short windows track recent baseline levels and volatility. To harvest long-range periodic gains without stale regime drift, \method{} anchors on $b_h$ and clips the long-bank adjustment within $2\times$ the recent reference scale $s_b$ (from short-bank mean $\mu_b$, std $\sigma_b$, and mean absolute first difference $d_b$):
\begin{equation}
\begin{aligned}
 s_b&=\max\{\sigma_b,\,d_b,\,10^{-5}|\mu_b|,\,10^{-5}\},\\
 \hat y_h&=b_h+\clip(\ell_h-b_h,\,-2s_b,\,2s_b),
\end{aligned}
 \label{eq:guard}
\end{equation}
equivalently projecting $\ell_h$ onto $[b_h-2s_b,b_h+2s_b]$ (returning $b_h$ directly on degenerate constant tails of $\geq16$ identical points). Algorithm~\ref{alg:inference} summarizes the complete single-request zero-shot inference procedure.

\begin{algorithm}[t]
\caption{Single-Request Zero-Shot Inference of \method{}}
\label{alg:inference}
\small
\begin{algorithmic}[1]
\Require History $x_{1:T}$, mask $m_{1:T}$, horizon $H$, hint $p_{\mathrm{meta}}$, frozen readout $\theta$ ($|\theta|=2{,}430$)
\Ensure Point forecast $\hat y_{1:H}\in\R^H$
\For{$k \in \{b, \ell\}$ with context cap $L_b{=}3072,\; L_\ell{=}16384$}
  \State $(x^{(k)}, m^{(k)}) \gets \tail_{L_k}(x_{1:T}, m_{1:T})$; forward-fill $\tilde x^{(k)}$
  \State Set backtest span $v$ and origins $\mathcal O$
  \State Discover base periods ($M{\le}2$) on prefix $c$ via $p_{\mathrm{meta}}$ and FFT
  \For{each operator specification $\mathcal C_s$ ($s=1,\ldots,S$)}
    \State Fit $\beta_s$ on $(\tilde x^{(k)}, m^{(k)})$; roll out $z_{1:H,s}^{(k)}$
  \EndFor
  \For{each backtest origin $o \in \mathcal O$}
    \State Refit $\mathcal C_{1:S}$ on $\tilde x^{(k)}_{1:o}$; roll out $v$ steps for $e_{o,s}$
  \EndFor
  \State Compute log-regret $R_s$ and backtest prior $q\in\Delta_S$
  \State Extract features $F\in\R^{S\times23}$ and context summary $g\in\R^8$
  \State Compute expert distributions $\alpha_{1:3}$ via $\theta$
  \State Compute outer context gate $\rho\in\Delta_3$ via $\theta$
  \State $w_s \gets \sum_{e=1}^3 \rho_e \alpha_{e,s}$; $\;\hat y^{(k)} \gets Z^{(k)}w$
  \State Release transient local parameters $\beta_{1:S}$
\EndFor
\State Set $b\gets\hat y^{(b)},\;\ell\gets\hat y^{(\ell)}$; compute short-bank scale $s_b$
\If{trailing $\ge 16$ points of $\tilde x^{(b)}$ are identical}
  \State $\hat y_{1:H} \gets b_{1:H}$
\Else
  \State $\hat y_h \gets b_h + \clip(\ell_h - b_h,\,-2s_b,\,2s_b)$ for $h=1,\ldots,H$
\EndIf
\State \Return $\hat y_{1:H}$
\end{algorithmic}
\end{algorithm}

\subsection{Cross-Source Pretraining}
\label{sec:training}

Cross-source pretraining optimizes only the 2,430 parameters $\theta$. On each source training window $i$ (capped at 3,072 history steps) with historical scale $a_i^{\mathrm{src}}$, valid future index set $\mathcal V_i$, and soft trajectory supervision $y_i^{\mathrm{teacher}}$ from a frozen teacher (Chronos-2-small)~\cite{hinton2015distilling} to smooth cross-domain decision boundaries, we define ground-truth and distillation normalized MAEs:
\begin{equation}
 A_i=\frac{\sum_{h\in\mathcal V_i}|\hat y_{i,h}^\theta-y_{i,h}|}{a_i^{\mathrm{src}}|\mathcal V_i|},\qquad
 D_i=\frac{\sum_{h=1}^{H_i}|\hat y_{i,h}^\theta-y_{i,h}^{\mathrm{teacher}}|}{a_i^{\mathrm{src}}H_i},
 \label{eq:train-target}
\end{equation}
optimizing the scale-robust log-loss against baseline constant $r_i$:
\begin{equation}
 \mathcal L_i=0.3\log(A_i+0.05)+0.7\log(D_i+0.05)-\log(r_i+0.05).
 \label{eq:training-loss}
\end{equation}
The pretraining corpus combines 11 real multi-domain datasets (traffic, energy demand, building load, meteorology) and 7 synthetic dynamical families (12,000 training and 2,200 real validation windows), weighted $0.8:0.2$ between real and synthetic batches under AdamW ($\text{lr}=10^{-3}$, weight decay $10^{-3}$, gradient clip $1.0$). At zero-shot inference, the teacher is discarded and only the 2,430 weights run.

\subsection{Complexity Analysis}
\label{sec:method-cost}

In space, persistent shared parameters are fixed at $|\theta|=2,430$ scalars; per request, each bank allocates at most 3,238 transient local scalars ($\leq148$ Cycle-AR weights, 18 residual-AR weights, and $\leq3,072$ phase bins), freed immediately upon completion. In time, each bank runs 1 full-window fit and $\leq3$ prefix backtest fits: Cycle-AR normal-matrix assembly and solve cost $O(Rq^2)$ and $O(q^3)$ ($R\leq2048,q\leq29$); spectral discovery costs $O(n\log n)$; trajectory rollout and convex mixing scale linearly as $O(SH)$; and readout inference requires fixed-size matrix--vector products in $O(ESFD)$ ($E=3,F=23,D=32$), independent of $T$ and $H$, enabling 10--100\,ms single-threaded CPU execution.

\section{Experimental Evaluation}
\label{sec:experiments}
\label{sec:deep-analysis}

We evaluate \method{}'s forecasting accuracy, single-request CPU efficiency, and internal mechanisms across four research questions:
\begin{itemize}
 \item \textbf{RQ1 (Cross-Benchmark Accuracy):} By decoupling local dynamics extrapolation from reliability matching, can 2.4K-parameter \method{} match or surpass large-scale TSFMs across long-term and heterogeneous zero-shot benchmarks?
 \item \textbf{RQ2 (Single-Request CPU Efficiency):} Accounting for dual-bank fitting and multi-origin backtesting, what are \method{}'s single-threaded CPU latency and peak memory?
 \item \textbf{RQ3 (Ablation of Core Modules):} How much do the hierarchical readout, backtest prior, multi-origin backtesting, long-history bank, and distillation contribute?
 \item \textbf{RQ4 (Mechanistic Verification):} What oracle potential does on-the-fly extrapolation span, does historical backtesting causally drive accuracy, and how does the readout adapt to cycle support?
\end{itemize}

\subsection{Experimental Setup}
\label{sec:eval-protocol}

\begin{figure}[t]
\centering
\includegraphics[width=\columnwidth]{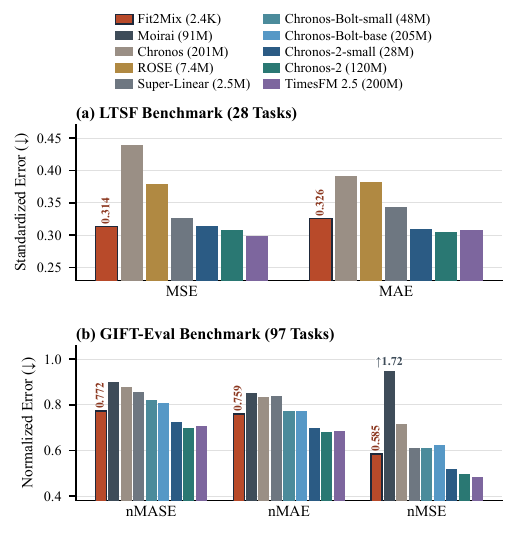}
\caption{Overall forecasting error on LTSF (28 tasks) and GIFT-Eval (97 tasks; lower is better). Legend parentheses denote shared pretrained parameters; prefix ``n'' indicates Seasonal Naive normalization, and Moirai's nMSE in (b) is 1.72 (truncated). Public LTSF entries for Chronos and ROSE follow~\cite{nochumsohn2026superlinear}; GIFT-Eval baselines are recomputed from pinned official results~\cite{giftPublicResults}.}
\Description{Two-panel grouped bar chart comparing Fit2Mix (2.4K) against lightweight and mainstream TSFMs on LTSF (MSE, MAE) and GIFT-Eval (nMASE, nMAE, nMSE).}
\label{fig:main-results}
\end{figure}

\noindent\textbf{Benchmarks.}~We evaluate across two standard benchmarks totaling 125 forecasting tasks: (i)~\textbf{LTSF} comprises 7 classic multivariate datasets (ETTh1, ETTh2, ETTm1, ETTm2, Electricity, Traffic, Weather) across horizons $H\in\{96,192,336,720\}$ (28 tasks), evaluated over all channels and rolling test windows under standard train-split normalization; and (ii)~\textbf{GIFT-Eval}~\cite{aksu2024gifteval} spans 7 domains, 28 dataset families, and 97 heterogeneous tasks (371,330 official evaluation windows) from minutely/secondly to yearly frequencies across short, medium, and long horizons.

\noindent\textbf{Baselines.}~We compare \method{} (2.4K shared parameters) against two zero-shot baseline families: (i)~lightweight pretrained forecasters \textbf{Super-Linear} (2.5M)~\cite{nochumsohn2026superlinear} and \textbf{ROSE} (7.4M)~\cite{wang2025rose}; and (ii)~mainstream TSFMs including sparse MoE models \textbf{Time-MoE$_{\text{base}}$} (113M) and \textbf{Time-MoE$_{\text{Large}}$} (453M)~\cite{shi2024timemoe}, long-context \textbf{Timer-XL} (84M)~\cite{liu2024timerxl}, masked encoder \textbf{Moirai} (91M)~\cite{woo2024moirai}, first-generation \textbf{TimesFM} (200M)~\cite{das2024decoder} and \textbf{Chronos} (201M)~\cite{ansari2024chronos}, patch-quantized \textbf{Chronos-Bolt-small} (48M) and \textbf{Chronos-Bolt-base} (205M)~\cite{aws2024chronosbolt}, and latest-generation \textbf{Chronos-2-small} (28M), \textbf{Chronos-2} (120M)~\cite{ansari2025chronos2}, and \textbf{TimesFM 2.5} (200M)~\cite{google2025timesfm25}.

\noindent\textbf{Metrics and Protocol.}~LTSF reports standardized MSE and MAE averaged equally across tasks under a unified 3,072-step lookback cap. GIFT-Eval reports Seasonal-Naive-normalized metrics (nMASE, nMAE, nMSE) aggregated via geometric mean across all 97 tasks per official protocol: each model uses its native lookback configuration (\method{} caps at 3,072 and 16,384), and public baselines are recomputed from pinned official per-task results against identical Seasonal Naive denominators~\cite{giftPublicResults}.

\begin{table*}[t]
\centering
\caption{Per-task MSE reduction of \method{} (2.4K shared parameters) over zero-shot baselines across 28 LTSF tasks: $\Delta = (E_{\mathrm{base}} - E_{\mathrm{\method}}) / E_{\mathrm{base}} \times 100\%$ (\textbf{bold} indicates lower error by \method{}). $\star$ denotes published zero-shot results~\cite{shi2024timemoe,nochumsohn2026superlinear}, with ``--'' marking omitted pretraining-overlap datasets; remaining baselines use an identical 3,072-step lookback cap. Bottom-right columns report mean MSE/MAE gains and parameter ratios.}
\label{tab:ltsf-baselines}
\scriptsize
\setlength{\tabcolsep}{2.4pt}
\renewcommand{\arraystretch}{1.10}
\begin{tabular}{lr*{16}{r}}
\toprule
\textbf{Baseline} & \textbf{Params} & \multicolumn{4}{c}{\textbf{ETTh1}} & \multicolumn{4}{c}{\textbf{ETTh2}} & \multicolumn{4}{c}{\textbf{ETTm1}} & \multicolumn{4}{c}{\textbf{ETTm2}} \\
\cmidrule(lr){3-6}\cmidrule(lr){7-10}\cmidrule(lr){11-14}\cmidrule(lr){15-18}
 & & 96 & 192 & 336 & 720 & 96 & 192 & 336 & 720 & 96 & 192 & 336 & 720 & 96 & 192 & 336 & 720 \\
\midrule
Super-Linear & 2.5M & \textbf{+5.6\%} & \textbf{+6.5\%} & \textbf{+5.8\%} & \textbf{+3.9\%} & -1.4\% & -0.9\% & -2.8\% & \textbf{+0.4\%} & -1.1\% & -0.9\% & \textbf{+0.9\%} & \textbf{+0.1\%} & -4.6\% & \textbf{+0.0\%} & \textbf{+3.2\%} & \textbf{+8.3\%} \\
ROSE$^\star$ & 7.4M & \textbf{+4.9\%} & \textbf{+2.9\%} & -0.8\% & -2.2\% & \textbf{+3.8\%} & -0.6\% & -5.0\% & -1.8\% & \textbf{+38.9\%} & \textbf{+31.5\%} & \textbf{+29.0\%} & \textbf{+24.8\%} & \textbf{+16.3\%} & \textbf{+10.2\%} & \textbf{+8.5\%} & \textbf{+11.1\%} \\
Timer-XL$^\star$ & 84M & \textbf{+1.5\%} & \textbf{+4.1\%} & \textbf{+2.6\%} & -1.5\% & -1.3\% & \textbf{+0.6\%} & -1.3\% & -1.3\% & \textbf{+1.3\%} & \textbf{+2.1\%} & \textbf{+3.8\%} & \textbf{+3.5\%} & \textbf{+0.8\%} & \textbf{+0.9\%} & \textbf{+0.8\%} & \textbf{+6.3\%} \\
Moirai$^\star$ & 91M & \textbf{+3.4\%} & \textbf{+5.8\%} & \textbf{+6.0\%} & \textbf{+4.0\%} & \textbf{+2.5\%} & \textbf{+7.4\%} & \textbf{+1.4\%} & \textbf{+3.4\%} & \textbf{+13.8\%} & \textbf{+9.7\%} & \textbf{+10.7\%} & \textbf{+9.8\%} & \textbf{+8.5\%} & \textbf{+13.2\%} & \textbf{+13.8\%} & \textbf{+19.6\%} \\
Time-MoE$_{\text{base}}^\star$ & 113M & -1.8\% & -1.1\% & \textbf{+0.9\%} & \textbf{+4.4\%} & \textbf{+6.0\%} & \textbf{+3.7\%} & \textbf{+5.2\%} & \textbf{+4.1\%} & \textbf{+7.4\%} & \textbf{+0.7\%} & \textbf{+2.5\%} & \textbf{+17.6\%} & \textbf{+6.7\%} & \textbf{+7.4\%} & \textbf{+12.5\%} & \textbf{+28.0\%} \\
Time-MoE$_{\text{Large}}^\star$ & 453M & -3.8\% & -0.1\% & \textbf{+0.9\%} & -0.5\% & \textbf{+5.1\%} & \textbf{+7.2\%} & \textbf{+11.1\%} & \textbf{+25.1\%} & -1.2\% & -1.3\% & \textbf{+0.4\%} & \textbf{+12.6\%} & \textbf{+4.8\%} & \textbf{+4.5\%} & \textbf{+15.8\%} & \textbf{+26.8\%} \\
TimesFM$^\star$ & 200M & \textbf{+12.2\%} & \textbf{+16.5\%} & \textbf{+19.1\%} & \textbf{+16.0\%} & \textbf{+9.0\%} & \textbf{+12.9\%} & \textbf{+12.1\%} & \textbf{+9.3\%} & \textbf{+13.3\%} & \textbf{+15.3\%} & \textbf{+16.5\%} & \textbf{+18.9\%} & \textbf{+7.1\%} & \textbf{+17.4\%} & \textbf{+21.2\%} & \textbf{+24.0\%} \\
Chronos$^\star$ & 201M & \textbf{+17.4\%} & \textbf{+21.1\%} & \textbf{+26.0\%} & \textbf{+51.3\%} & \textbf{+7.0\%} & \textbf{+12.0\%} & \textbf{+13.6\%} & \textbf{+19.8\%} & \textbf{+31.1\%} & \textbf{+38.2\%} & \textbf{+43.9\%} & \textbf{+53.9\%} & \textbf{+5.7\%} & \textbf{+8.5\%} & \textbf{+13.0\%} & \textbf{+22.8\%} \\
Chronos-2-small & 28M & \textbf{+1.7\%} & \textbf{+8.5\%} & \textbf{+9.8\%} & \textbf{+1.8\%} & -3.3\% & \textbf{+2.8\%} & \textbf{+2.0\%} & -3.2\% & -5.6\% & -0.5\% & \textbf{+3.2\%} & \textbf{+10.1\%} & -13.9\% & -3.5\% & \textbf{+2.8\%} & \textbf{+8.2\%} \\
Chronos-2 & 120M & \textbf{+1.6\%} & \textbf{+7.0\%} & \textbf{+9.9\%} & \textbf{+4.5\%} & -2.6\% & \textbf{+2.3\%} & -0.2\% & -8.2\% & -4.7\% & -0.5\% & \textbf{+3.5\%} & \textbf{+7.7\%} & -16.6\% & -5.5\% & -1.6\% & \textbf{+0.4\%} \\
TimesFM 2.5 & 200M & \textbf{+1.2\%} & \textbf{+4.1\%} & \textbf{+2.6\%} & -6.6\% & -4.4\% & \textbf{+1.9\%} & \textbf{+1.6\%} & -5.0\% & -2.4\% & \textbf{+1.9\%} & \textbf{+4.2\%} & \textbf{+6.2\%} & -10.3\% & -2.4\% & \textbf{+2.0\%} & \textbf{+8.0\%} \\
\midrule
\textbf{Baseline} & \textbf{Params} & \multicolumn{4}{c}{\textbf{Electricity}} & \multicolumn{4}{c}{\textbf{Traffic}} & \multicolumn{4}{c}{\textbf{Weather}} & \multicolumn{4}{c}{\textbf{Overall (vs. \method{})}} \\
\cmidrule(lr){3-6}\cmidrule(lr){7-10}\cmidrule(lr){11-14}\cmidrule(lr){15-18}
 & & 96 & 192 & 336 & 720 & 96 & 192 & 336 & 720 & 96 & 192 & 336 & 720 & Tasks & Ratio & $\overline{\Delta\text{MSE}}$ & $\overline{\Delta\text{MAE}}$ \\
\midrule
Super-Linear & 2.5M & \textbf{+5.9\%} & \textbf{+5.4\%} & \textbf{+5.1\%} & \textbf{+4.9\%} & \textbf{+5.1\%} & \textbf{+5.5\%} & \textbf{+6.5\%} & \textbf{+15.5\%} & \textbf{+0.3\%} & \textbf{+3.6\%} & \textbf{+4.7\%} & \textbf{+7.2\%} & 28 & 1,029$\times$ & \textbf{+3.8\%} & \textbf{+5.2\%} \\
ROSE$^\star$ & 7.4M & \textbf{+34.1\%} & \textbf{+30.3\%} & \textbf{+28.1\%} & \textbf{+23.5\%} & \textbf{+29.8\%} & \textbf{+27.9\%} & \textbf{+27.2\%} & \textbf{+25.4\%} & \textbf{+21.9\%} & \textbf{+17.2\%} & \textbf{+11.3\%} & \textbf{+9.1\%} & 28 & 3,045$\times$ & \textbf{+17.4\%} & \textbf{+14.9\%} \\
Timer-XL$^\star$ & 84M & \textbf{+2.3\%} & \textbf{+3.9\%} & \textbf{+4.2\%} & \textbf{+4.6\%} & -- & -- & -- & -- & \textbf{+8.7\%} & \textbf{+10.4\%} & \textbf{+9.7\%} & \textbf{+13.2\%} & 24 & 34.6K$\times$ & \textbf{+3.1\%} & \textbf{+4.4\%} \\
Moirai$^\star$ & 91M & \textbf{+13.9\%} & \textbf{+12.7\%} & \textbf{+9.3\%} & \textbf{+8.4\%} & -- & -- & -- & -- & \textbf{+29.0\%} & \textbf{+26.9\%} & \textbf{+13.5\%} & \textbf{+17.1\%} & 24 & 37.4K$\times$ & \textbf{+10.3\%} & \textbf{+3.7\%} \\
Time-MoE$_{\text{base}}^\star$ & 113M & -- & -- & -- & -- & -- & -- & -- & -- & \textbf{+2.4\%} & \textbf{+5.7\%} & \textbf{+9.7\%} & \textbf{+26.1\%} & 20 & 46.5K$\times$ & \textbf{+8.2\%} & \textbf{+8.3\%} \\
Time-MoE$_{\text{Large}}^\star$ & 453M & -- & -- & -- & -- & -- & -- & -- & -- & \textbf{+1.8\%} & \textbf{+7.9\%} & \textbf{+15.0\%} & \textbf{+25.5\%} & 20 & 186K$\times$ & \textbf{+9.0\%} & \textbf{+8.1\%} \\
TimesFM$^\star$ & 200M & -- & -- & -- & -- & -- & -- & -- & -- & -- & -- & -- & -- & 16 & 82.3K$\times$ & \textbf{+15.5\%} & \textbf{+7.6\%} \\
Chronos$^\star$ & 201M & \textbf{+10.6\%} & \textbf{+14.7\%} & \textbf{+20.7\%} & \textbf{+32.8\%} & \textbf{+28.6\%} & \textbf{+28.4\%} & \textbf{+28.0\%} & \textbf{+36.2\%} & \textbf{+23.1\%} & \textbf{+22.7\%} & \textbf{+21.2\%} & \textbf{+22.2\%} & 28 & 82.7K$\times$ & \textbf{+28.6\%} & \textbf{+16.9\%} \\
Chronos-2-small & 28M & -8.0\% & -6.6\% & -5.0\% & -3.8\% & -11.9\% & -8.3\% & -6.8\% & -4.5\% & -9.1\% & -2.6\% & \textbf{+2.9\%} & \textbf{+8.6\%} & 28 & 11.5K$\times$ & \textbf{+0.0\%} & -5.0\% \\
Chronos-2 & 120M & -12.4\% & -8.4\% & -7.0\% & -6.4\% & -14.4\% & -10.3\% & -8.4\% & -5.6\% & -12.3\% & -6.3\% & -2.6\% & \textbf{+0.8\%} & 28 & 49.4K$\times$ & -2.0\% & -6.9\% \\
TimesFM 2.5 & 200M & -8.0\% & -5.3\% & -4.9\% & -4.3\% & -42.7\% & -41.8\% & -37.5\% & -30.1\% & -7.6\% & -1.6\% & \textbf{+4.5\%} & \textbf{+14.1\%} & 28 & 82.3K$\times$ & -4.9\% & -5.7\% \\
\bottomrule
\end{tabular}
\end{table*}

\subsection{Main Forecasting Results (RQ1)}
\label{sec:ltsf-accuracy}

\begin{figure}[t]
\centering
\includegraphics[width=\columnwidth]{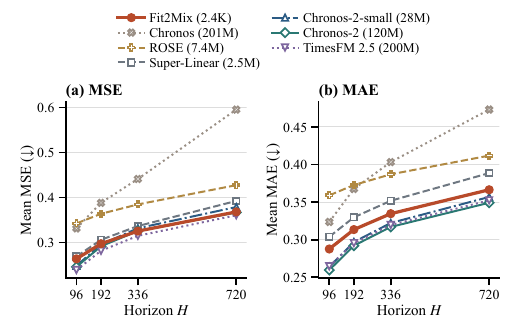}
\caption{Horizon-averaged MSE and MAE across $H\in\{96,192,336,720\}$ on all 28 LTSF tasks. \method{} exhibits a notably flatter error growth slope than Chronos, ROSE, and Super-Linear, overtaking Chronos-2-small at long horizons ($H=336,720$).}
\Description{Line plots of mean MSE and MAE versus horizon H=96, 192, 336, 720 across 28 LTSF tasks.}
\label{fig:ltsf-horizons}
\end{figure}

\noindent\textbf{Decoupling dynamics extrapolation from reliability matching enables a 2.4K-parameter model to outperform models 3--5 orders of magnitude larger.}~Figure~\ref{fig:main-results} and Table~\ref{tab:ltsf-baselines} report aggregate and per-task comparisons. Under an identical 3,072-step context budget, 2,430-parameter \method{} reduces LTSF mean MSE and MAE by 3.8\% and 5.2\% over Super-Linear (2.5M, $1{,}029\times$ larger), winning across every horizon on multivariate Electricity, Traffic, and Weather. Focusing shared capacity on posterior reliability matching over on-the-fly trajectories adapts to arbitrary frequencies and phases far more effectively than freezing static linear projection experts.

\noindent\textbf{On-the-fly dynamics extrapolation eliminates the waveform-memorization overhead of large TSFMs.}~Compared with 1M--453M baselines (Figure~\ref{fig:main-results}(a), Table~\ref{tab:ltsf-baselines}), \method{} achieves substantial gains at $3\times10^3$ to $1.86\times10^5\times$ parameter compression: across all 28 tasks, it cuts mean MSE by 17.4\% over ROSE (7.4M) and 28.6\% over Chronos (201M) (14.9\% and 16.9\% in MAE); on shared tasks, it lowers mean MSE by 8.2\% and 9.0\% over Time-MoE$_{\text{base}}$ (113M) and Time-MoE$_{\text{Large}}$ (453M), and by 10.3\%, 3.1\%, and 15.5\% over Moirai (91M), Timer-XL (84M), and TimesFM (200M). Meanwhile, \method{} matches the 28-task mean MSE (0.3136) of Chronos-2-small (28M, $11.5\text{K}\times$ larger) and remains competitive with 100M--200M Chronos-2 and TimesFM 2.5.

\noindent\textbf{Root-constrained recurrences and full-horizon convex mixing curb long-horizon error accumulation.}~As $H$ grows from 96 to 336 and 720 (Figure~\ref{fig:ltsf-horizons}), autoregressive token generator Chronos and ROSE suffer steep error escalation, whereas \method{} maintains a gentle slope: at $H=720$, \method{} lowers 7-dataset mean MSE by 38.2\%, 13.9\%, and 6.2\% over Chronos, ROSE, and Super-Linear, beats Time-MoE$_{\text{Large}}$ by 25.1\% and 26.8\% on ETTh2 and ETTm2, and overtakes Chronos-2-small at $H\in\{336,720\}$ (matching or beating Chronos-2 and TimesFM 2.5 at $H=720$ on ETTh1, ETTm1, ETTm2, and Weather). Root-stabilized operators paired with horizon-wide convex weights prevent the compounding phase drift of autoregressive patch rollouts.

\noindent\textbf{Dimensionless backtesting representations generalize robustly across sampling rates and domains.}~On the 97-task GIFT-Eval benchmark (Figure~\ref{fig:main-results}(b)), frozen 2.4K-parameter \method{} attains 0.7718 nMASE, 0.7594 nMAE, and 0.5846 nMSE, outperforming 5 pretrained baselines 3--5 orders of magnitude larger: it reduces nMASE by 14.34\% over Moirai (91M, 0.9010), 11.87\% over Chronos (201M, 0.8758), 9.92\% over Super-Linear (2.5M, 0.8568), 6.12\% over Chronos-Bolt-small (48M, 0.8221), and 4.43\% over Chronos-Bolt-base (205M, 0.8076). Scale-normalized relative regret across multiple origins strips away domain-specific units and frequencies for reliable zero-shot transfer.

\subsection{Single-Request CPU Efficiency (RQ2)}
\label{sec:cpu-cost}

\begin{figure}[t]
\centering
\includegraphics[width=\columnwidth]{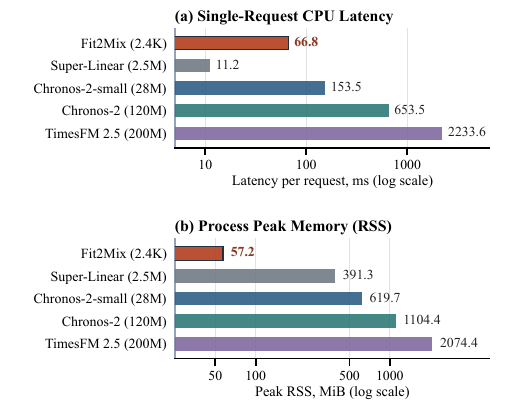}
\caption{Single-request CPU latency and peak RSS on an Intel Xeon Platinum 8380 host (single process/thread, batch size 1, lookback cap 3,072), including dual-bank fitting, multi-origin backtesting, and readout inference for \method{}.}
\Description{Two-panel log-scale horizontal bar chart showing Fit2Mix achieving 66.8 ms latency and 57.2 MiB peak RSS against Super-Linear, Chronos-2-small, Chronos-2, and TimesFM 2.5.}
\label{fig:cpu-cost}
\end{figure}

\noindent\textbf{Closed-form local fitting plus a 2.4K readout delivers sub-70\,ms latency and minimal memory footprint on single-threaded CPUs.}~To reflect online serving, we benchmark all 28 LTSF configurations with warm-up and 3 timed repeats (84 single-series requests, batch size 1, single-threaded BLAS/OpenMP, context 3,072) on an Intel Xeon Platinum 8380 server (Figure~\ref{fig:cpu-cost}). Including dual-bank fitting and 3-origin backtesting, \method{} averages \textbf{66.8\,ms} per request---\textbf{2.30$\times$}, \textbf{9.78$\times$}, and \textbf{33.44$\times$} faster than Chronos-2-small (153.5\,ms), Chronos-2 (653.5\,ms), and TimesFM 2.5 (2,233.6\,ms). Because transient local slots are released per request, pure-NumPy \method{} consumes only \textbf{57.2\,MiB} peak RSS (Figure~\ref{fig:cpu-cost}(b))---90.8\%--97.2\% below 28M--200M TSFMs (619.7--2,074.4\,MiB) and \textbf{85.38\%} below lightweight Super-Linear (391.3\,MiB), making it well suited for in-database forecasting UDFs, streaming monitors, and edge nodes.

\subsection{Ablation Study (RQ3)}
\label{sec:component-ablation}
\label{sec:continuation-stability}

\begin{figure}[t]
\centering
\includegraphics[width=\columnwidth]{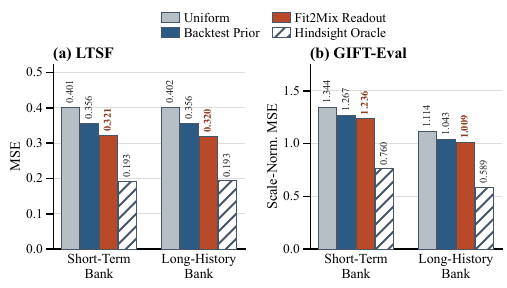}
\caption{Combination-space potential under fixed candidate matrix $Z$ on LTSF (28 tasks) and GIFT-Eval (97 tasks) across both banks. \method{}'s readout consistently outperforms Uniform and Backtest Prior, approaching the Hindsight Oracle.}
\Description{Four-panel bar chart comparing Uniform, Backtest Prior, Fit2Mix Readout, and Hindsight Oracle MSE across LTSF and GIFT-Eval for Short-Term and Long-History banks.}
\label{fig:mechanisms-candidates}
\end{figure}

\begin{table}[t]
\centering
\caption{Core module ablations across all 97 GIFT-Eval tasks (371,330 test windows; Sections~\ref{sec:replay}--\ref{sec:training}). Metrics are normalized by Seasonal Naive ($\downarrow$); $\Delta$nMASE reports relative degradation upon removal.}
\label{tab:mechanism-ratios}
\small
\setlength{\tabcolsep}{3.3pt}
\begin{tabular}{lrrrr}
\toprule
Ablation Variant & nMASE & nMAE & nMSE & $\Delta$nMASE \\
\midrule
\textbf{\method{} (Full Model)} & \textbf{0.7718} & \textbf{0.7594} & \textbf{0.5846} & -- \\
w/o Teacher Distillation & 0.7774 & 0.7632 & 0.5874 & +0.73\% \\
w/o Long-History Bank & 0.7877 & 0.7762 & 0.6071 & +2.06\% \\
w/o Multi-Origin Backtesting & 0.8299 & 0.8252 & 0.6150 & +7.53\% \\
w/o Hierarchical Readout & 0.9301 & 0.9120 & 0.6788 & +20.51\% \\
w/o Readout \& Backtest Prior & 1.0667 & 1.0370 & 0.8231 & +38.22\% \\
\bottomrule
\end{tabular}
\end{table}

\noindent\textbf{The hierarchical matching readout is the primary driver turning candidate diversity into forecast accuracy.}~Holding the candidate catalog fixed, Table~\ref{tab:mechanism-ratios} ablates each reliability-matching and training module on GIFT-Eval. Removing both the readout and backtest prior (uniform averaging) degrades nMASE by +38.22\% to 1.0667; retaining the multi-origin backtest prior $q$ without the 2.4K readout still leaves nMASE 20.51\% worse than the full model (i.e., the learned readout cuts error by 17.02\% beyond heuristic backtest weighting), showing that joint reasoning over backtest regret and structural support is essential.

\begin{table}[t]
\centering
\caption{Spearman rank correlation ($\rho$) between multi-origin historical backtesting error and true future candidate MAE. Near-horizon denotes steps $\leq v$ (28 LTSF, 97 GIFT-Eval tasks); far-horizon denotes steps $> v$ (21 LTSF, 46 GIFT-Eval tasks).}
\label{tab:replay-corr}
\small
\setlength{\tabcolsep}{4.2pt}
\begin{tabular}{llccc}
\toprule
Benchmark & State Bank & Full $\rho$ & Near $\rho$ & Far $\rho$ \\
\midrule
LTSF & Short-Term Bank & 0.5491 & 0.5540 & 0.4880 \\
LTSF & Long-History Bank & 0.5516 & 0.5569 & 0.4905 \\
GIFT-Eval & Short-Term Bank & 0.5205 & 0.5166 & 0.5291 \\
GIFT-Eval & Long-History Bank & 0.5288 & 0.5243 & 0.5460 \\
\bottomrule
\end{tabular}
\end{table}

\begin{table*}[t]
\centering\small
\caption{Posterior periodic weight response and forecasting accuracy of the hierarchical matching readout across visible cycle repetitions $N$ (averaged equally over stationary periodic, slow amplitude drift, and periodic + AR residual regimes across 4 horizons and 32 paired seeds). Periodic weight sums posterior weights over all cyclic candidates ($p_s>1.5$); MSE ratio divides learned-readout MSE by backtest-prior MSE ($<1$ favors the learned readout), with 95\% stratified bootstrap CIs.}
\label{tab:analysis-support}
\setlength{\tabcolsep}{3.4pt}
\begin{tabular}{rlrrrrc}
\toprule
Visible Cycles $N$ & State Bank & Backtest Prior MSE & \method{} Readout MSE & Prior Periodic Wt. & Readout Periodic Wt. & MSE Ratio [95\% CI] \\
\midrule
2 & Short-Term Bank & 0.7442 & 0.8375 & 70.60\% & 40.24\% & 1.1254 [0.9026, 1.3615] \\
2 & Long-History Bank & 0.7447 & 0.8366 & 70.70\% & 40.99\% & 1.1234 [0.8974, 1.3618] \\
4 & Short-Term Bank & 0.4555 & \textbf{0.3025} & 77.72\% & 71.66\% & \textbf{0.6640} [0.6006, 0.7294] \\
4 & Long-History Bank & 0.4548 & \textbf{0.2929} & 77.77\% & 72.99\% & \textbf{0.6441} [0.5826, 0.7075] \\
8 & Short-Term Bank & 0.1424 & \textbf{0.0721} & 87.30\% & 99.81\% & \textbf{0.5065} [0.4742, 0.5375] \\
8 & Long-History Bank & 0.1410 & \textbf{0.0719} & 87.32\% & 99.81\% & \textbf{0.5098} [0.4771, 0.5418] \\
16 & Short-Term Bank & 0.1308 & \textbf{0.0699} & 87.93\% & 99.92\% & \textbf{0.5344} [0.5026, 0.5688] \\
16 & Long-History Bank & 0.1307 & \textbf{0.0698} & 87.92\% & 99.92\% & \textbf{0.5340} [0.5020, 0.5684] \\
\bottomrule
\end{tabular}
\end{table*}

\noindent\textbf{Multi-origin backtesting, dual-bank fusion, and teacher distillation jointly reinforce cross-regime robustness.}~Retraining the readout while masking backtesting features and resetting the prior to uniform (\emph{w/o Multi-Origin Backtesting}) worsens nMASE by +7.53\% (0.8299), confirming that static summary statistics cannot substitute for instance-level backtesting evidence. Dropping the 16,384-step long-history bank worsens nMASE by +2.06\% and nMSE by +3.85\%, validating bounded long-range periodic fusion. Removing teacher trajectory distillation changes nMASE by only +0.73\% (0.7774), confirming that \method{}'s gains stem fundamentally from its decoupled architecture and reliability-matching design rather than teacher imitation.

\subsection{Mechanistic Analysis (RQ4)}
\label{sec:mechanism-evidence}
\label{sec:appendix-replay-intervention}
\label{sec:mechanism-boundaries}

\noindent\textbf{Oracle Combination Potential and Variance Reduction.}~Fixing candidate matrix $Z$, we solve for the hindsight oracle lower bound $L_*=\min_{w\in\Delta_S}\frac{1}{|\mathcal V|}\sum_{h\in\mathcal V}((Zw)_h-y_h)^2$. As shown in Figure~\ref{fig:mechanisms-candidates}, parameter-free local operators already span a rich hypothesis space (LTSF hindsight oracle MSE of 0.193), within which our learned readout lowers LTSF MSE from 0.356 (Backtest Prior) to 0.320---closing over 21\% of the prior-to-oracle gap---and consistently reduces normalized MSE on GIFT-Eval, empirically confirming Eq.~\eqref{eq:combination-error}.

\begin{figure}[!htb]
\centering
\includegraphics[width=\columnwidth]{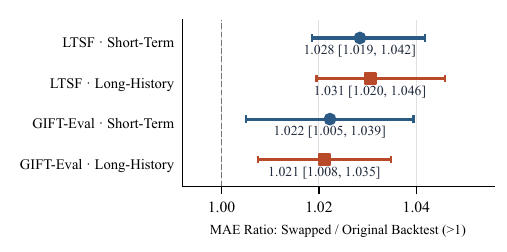}
\caption{Paired causal intervention on multi-origin backtesting features. Fixing $Z$ and static structural features while swapping backtesting error features across matched neighbor series consistently degrades MAE (95\% CIs $>1$).}
\Description{Confidence interval plot showing MAE ratios between 1.021 and 1.031 with 95\% CIs strictly above 1.0 across LTSF and GIFT-Eval banks when backtest features are swapped.}
\label{fig:mechanisms-replay}
\end{figure}

\noindent\textbf{Backtest-to-Future Rank Correlation and Causal Intervention.}~Table~\ref{tab:replay-corr} reports Spearman rank correlations ($\rho$) between multi-origin backtesting error and true future candidate MAE: full-horizon $\rho$ reaches 0.55 on LTSF and 0.52--0.53 on GIFT-Eval, remaining robust at 0.49--0.55 even on far-horizon segments beyond backtest span $v$. Furthermore, in Figure~\ref{fig:mechanisms-replay}, we perform a paired causal intervention that keeps $Z$, static support features, and $\theta$ untouched while swapping backtesting error features with a structural neighbor from the same task: MAE degrades significantly across all benchmarks and banks (ratios $1.021\text{--}1.031$, 95\% CIs strictly $>1$), proving causal reliance on instance-specific backtesting feedback.

\begin{figure*}[t]
\centering
\includegraphics[width=\textwidth]{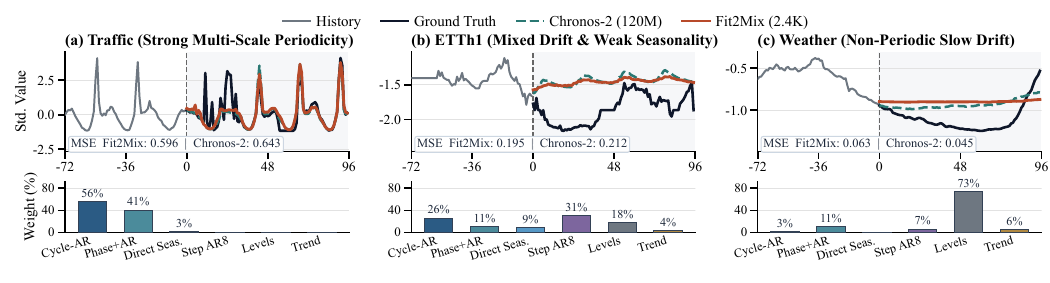}
\caption{Qualitative comparison of \method{} (2.4K) vs.\ Chronos-2 (120M) and Ground Truth on three real LTSF series ($H=96$, lookback 1,024), with \method{}'s readout weights by candidate family (bottom).}
\Description{Three-column figure showing forecast trajectories (top) and readout candidate-family weight bar charts (bottom) on Traffic, ETTh1, and Weather.}
\label{fig:qualitative}
\end{figure*}

\noindent\textbf{Cycle-Support-Adaptive Reliability Matching.}~Table~\ref{tab:analysis-support} varies visible cycle repetitions $N\in\{2,4,8,16\}$ across paired synthetic series (stationary periodic, slow amplitude drift, and periodic + AR residuals). When $N=2$---where high-order cyclic operators easily overfit noise---the readout suppresses periodic weight to $\sim$40\% (vs.\ 70.6\% under the backtest prior). As $N$ grows to 4, 8, and 16 cycles, posterior periodic weight rises smoothly to 72\% and $>99.8\%$, cutting MSE by 33.6\%--49.4\% relative to the backtest prior and demonstrating adaptive trade-offs between conservative baselines and rich cyclic extrapolation.

\subsection{Qualitative Forecast Visualization}
\label{sec:qualitative}

Figure~\ref{fig:qualitative} compares \method{} (2.4K) with Chronos-2 (120M) across three regimes. On periodic \textbf{Traffic} (a), backtesting assigns 99.8\% weight to cyclic operators (56\% Cycle-AR, 41\% Phase+AR, 3\% Direct Seasonal), beating Chronos-2 (MSE 0.596 vs.\ 0.643). On mixed \textbf{ETTh1} (b), it blends residual AR8 (31\%) and levels/trend (22\%) with cyclic operators (46\%), lowering MSE (0.195 vs.\ 0.212). On non-periodic \textbf{Weather} (c), it puts 86\% weight on levels (73\%), step AR8 (7\%), and trend (6\%), avoiding spurious cycles while tracking Chronos-2 (0.063 vs.\ 0.045).

\section{Discussion and Limitations}
\label{sec:discussion}

\noindent\textbf{In-Database and Edge Deployment.}~Mainstream TSFMs (28M--200M) require GPU microservices, gigabytes of RAM, and cross-process tensor serialization. By contrast, \method{} stores only 2,430 \texttt{float32} weights ($\approx 9.7$\,KB), fitting in L1 cache and running in-process as a native database UDF or on edge nodes without GPUs or RPCs. Its 57.2\,MiB RSS and 66.8\,ms CPU latency---comparable to or faster than large TSFMs on an RTX 5060 Ti GPU (Appendix~\ref{sec:app-gpu})---scale lock-free across CPU worker cores, since Algorithm~\ref{alg:inference} keeps no mutable cross-request state and frees all local parameters immediately after each query.

\noindent\textbf{Limitations and Applicability Boundaries.}~Four boundaries govern when \method{} can underperform large TSFMs: (i)~\emph{Scarce cycles ($N=2$)}: with two cycles, backtesting has minimal cyclic support and Cycle-AR risks overfitting noise, so the readout caps periodic weight at $\sim$40\% (Table~\ref{tab:analysis-support}); in synthetic tests (Appendix~\ref{sec:app-mechanisms}), all 24/96 degraded cells occur at $N=2$ ($+12.5\%$ MSE vs.\ prior), whereas all $N\geq 4$ cells cut MSE by 20\%--59\%. (ii)~\emph{Structural breaks and unseen patterns}: local fitting cannot extrapolate abrupt shifts or first-time shocks (e.g., $t\in[10,28]$ in Figure~\ref{fig:qualitative}(a)); the guard (Eq.~\eqref{eq:guard}) bounds correction size rather than guaranteeing tail-error gains (Appendix~\ref{sec:app-mechanisms}). (iii)~\emph{Univariate scope}: channels are forecast independently without cross-channel covariates. (iv)~\emph{Point forecasts only}: \method{} emits point estimates rather than quantile intervals.

\section{Conclusion}
\label{sec:conclusion}

Guided by a Bayesian decomposition, we proposed \method{} to decouple on-the-fly local extrapolation from a 2.4K-parameter reliability readout across dual state banks. On 125 LTSF and GIFT-Eval tasks, it beats lightweight and mainstream TSFMs with 3--5 orders fewer parameters (66.8\,ms, 57.2\,MiB RSS). Future work will explore prediction intervals and cross-channel sharing.

\section*{AI Usage Disclosure.}~We used GPT 6-Astra to assist with code implementation and Gemini 4-Neon to assist with manuscript writing, and take full responsibility for all content in this paper.

\bibliographystyle{ACM-Reference-Format}
\bibliography{references}
\appendix
\section{Implementation and Hyperparameters}
\label{sec:app-impl}

\noindent\textbf{Period Discovery \& Stability.}~With truncated length $n$ and earliest-origin prefix length $c$ ($c=n$ if none), up to $M\leq 2$ base periods are selected in $[1,\allowbreak\max(1,\allowbreak\min(512,\allowbreak\lfloor c/2\rfloor))]$: any valid $p_{\mathrm{meta}}$ is prioritized, and remaining slots come from top-8 FFT peaks over the last $\leq 2{,}048$ prefix points (affine-detrended, Hann-windowed, $\geq 5\%$ spacing, fallback $p=1$). Levels use $\{8,32,128\}$-step means/medians; damped trend uses width $w=\min(32,\lfloor n/2\rfloor)$ and damping $0.98$; decayed recurrences use $m\in\{2,8\}$. Cycle-AR ($q_0\in\{8,29\}$, $q=\min(q_0,\max(1,\lfloor(n-8)/(p+1)\rfloor))$, $\leq 2{,}048$ rows) applies ridge penalty $\lambda=0.01\max(\operatorname{tr}(X^\top X)/q,10^{-12})$ toward $e_1$ (Eqs.~\eqref{eq:local-fit}--\eqref{eq:sum-one-fit}), enforcing $\|a\|_1\leq 30$ and root moduli $\leq 1+10^{-8}$ (free) or non-unit $\leq 1-10^{-8}$ (sum-to-one), radially shrinking roots $>0.995$ and falling back to $e_1$ if rows $<\max(8,q+2)$ or unstable. Residual AR8 fits trailing $n_r\leq 512$ steps with $q_r=\min(8,\max(1,\lfloor(n_r-8)/2\rfloor))$, penalty $0.1\max(\operatorname{tr}(X^\top X)/q_r,10^{-8})$, falling back to AR(1) in $[-0.98,0.98]$ if $\|a\|_1>10$ or root $>1+10^{-8}$; all AR outputs clip at $\pm 30\times$ seasonal-difference MAD around the recent median.

\noindent\textbf{Backtesting \& Pretraining.}~Backtesting uses $v=\min(H,\allowbreak 128,\allowbreak \max(1,\lfloor n/5\rfloor))$ and $\leq 3$ origins $n-jv\geq 8$ (Eq.~\eqref{eq:replay-origins}); prefix scale $a_o=\max(\sigma,\allowbreak 10^{-5}|\mu|,\allowbreak 10^{-4})$ ($1$ if $\sigma\leq 10^{-8}$), zeroing error features and setting prior to \texttt{last} if $\mathcal J=\emptyset$. Features clip to $[-50,50]$ then $[-10,10]$. Pretraining optimizes only the 2,430 weights $\theta$ (Table~\ref{tab:app-params}) on 12,000 train and 2,200 real validation windows across 11 real domains (traffic, demand, building, weather, M3/NN5) and 7 synthetic regimes (trend, level shift, AR, seasonal, intermittent, noise, drift), distilling frozen Chronos-2-small (28M, median, cap 3,072) via Eq.~\eqref{eq:training-loss} (4 real/group + 11 synthetic per batch, $0.8:0.2$ weight). We run AdamW ($\text{lr}=10^{-3}$, wd $10^{-3}$, clip $1.0$, seed 6121) for 4,000 steps on the short-term bank, selecting step 3,400 by first strict validation minimum and sharing $\theta$ across both banks.

\begin{table}[!htb]
\centering\scriptsize
\caption{Breakdown of the 2,430 shared parameters ($\approx 9.72$\,KB in \texttt{float32}).}
\label{tab:app-params}
\setlength{\tabcolsep}{3.5pt}
\begin{tabular}{llrr}
\toprule
Component & Shape & Count & Share \\
\midrule
Scorer weights $W_{1:3}$ / biases $b_{1:3}$ / out $v_{1:3}$ & $3\times(32\!\times\!23,32,32)$ & 2,400 & 98.77\% \\
Log-prior trust $\eta_{1:3}$ / gate $A,c_g$ & $3\!\times\!1,\ 3\!\times\!8,\ 3\!\times\!1$ & 30 & 1.23\% \\
\midrule
\textbf{Total Shared Parameters $|\theta|$} & & \textbf{2,430} & \textbf{100.0\%} \\
\bottomrule
\end{tabular}
\end{table}

\section{Multi-Seed Training Stability}
\label{sec:app-seeds}

Table~\ref{tab:app-seed-stability} reports mean $\pm$ std over three continuation runs (seeds 6122--6124) from the same parent checkpoint on 16,445 GIFT-Eval and 19,456 LTSF diagnostic windows. Mixed supervision shows $<0.06\%$ GIFT and $<0.16\%$ LTSF relative std, confirming results are not seed-cherry-picked; truth-only stays within $+0.3\%$--$+0.6\%$, while masking backtest scores degrades GIFT MASE by $+8.1\%$ and LTSF MSE by $+3.6\%$.

\begin{table}[!htb]
\centering\scriptsize
\caption{Multi-seed stability (seeds 6122--6124; mean $\pm$ std; ratios vs.\ deployed).}
\label{tab:app-seed-stability}
\setlength{\tabcolsep}{2.2pt}
\begin{tabular}{lcccc}
\toprule
Regime & GIFT MASE & GIFT Ratio & LTSF MSE & LTSF Ratio \\
\midrule
Mixed (Full) & $1.0047\pm.0006$ & $1.0004\pm.0006$ & $0.3200\pm.0005$ & $1.0007\pm.0016$ \\
Truth-Only & $1.0075\pm.0008$ & $1.0031\pm.0008$ & $0.3219\pm.0003$ & $1.0065\pm.0016$ \\
No Backtest & $1.0861\pm.0011$ & $1.0814\pm.0011$ & $0.3310\pm.0019$ & $1.0358\pm.0060$ \\
\bottomrule
\end{tabular}
\end{table}

\section{Supplementary Mechanism Results}
\label{sec:app-mechanisms}

\noindent\textbf{Guard \& Structural Features.}~Isolating Eq.~\eqref{eq:guard} against unguarded $\ell$ shows clipping triggers on only 4/19,456 LTSF windows (MAE ratio $1.0000$), 22/2,146 GIFT-Eval windows (30 altered: 21 improved, 9 worsened; ratio $0.9999$ [0.9995, 1.0002]; 95th/99th percentiles unchanged), and 0/1,536 synthetic windows, confirming its role as a conservative safety bound. In 4-fold ridge regression ($\alpha=1$) predicting $\log(1+\MAE_{\mathrm{future}}/a_n)$, adding structural features ($N,H/p$, support, stability) reduces out-of-fold MSE by $0.94\%$ (short-term, 95\% CI $[0.233,2.682]\times 10^{-4}$) and $0.86\%$ (long-history, $[0.142,2.516]\times 10^{-4}$).

\noindent\textbf{Synthetic Regime-by-Horizon Breakdown.}~Table~\ref{tab:app-synth-combined} disaggregates Table~\ref{tab:analysis-support} across all 3 synthetic regimes and horizons (short-term bank; long-history bank matches within $2.8$\,pp): all 24 degraded cells occur strictly at $N=2$, while every $N\geq 4$ cell reduces MSE by $+19.9\%$ to $+58.8\%$.

\begin{table}[!htb]
\centering\scriptsize
\caption{Relative MSE reduction $100(1-L_{\mathrm{learned}}/L_{\mathrm{prior}})$ (\%) on synthetic regimes (Short-Term Bank; 32 paired seeds, $p\in\{24,96\}$; $H/p\in\{0.5,1,2,4\}$; positive favors readout).}
\label{tab:app-synth-combined}
\setlength{\tabcolsep}{2.2pt}
\begin{tabular}{rccc}
\toprule
$N$ & Stationary Periodic & Slow Amp.\ Drift & Periodic + AR(1) \\
\midrule
2 & $-2.1$/$-9.2$/$-6.2$/$-2.5$ & $-12.4$/$-16.2$/$-12.0$/$-6.4$ & $-21.2$/$-25.9$/$-22.3$/$-16.1$ \\
4 & $+52.8$/$+38.0$/$+35.0$/$+29.6$ & $+52.6$/$+37.4$/$+34.3$/$+28.8$ & $+58.8$/$+33.3$/$+28.7$/$+19.9$ \\
8 & $+44.7$/$+45.3$/$+47.8$/$+52.8$ & $+43.9$/$+45.1$/$+46.6$/$+50.0$ & $+53.3$/$+50.2$/$+52.9$/$+57.3$ \\
16 & $+43.0$/$+42.3$/$+45.6$/$+50.0$ & $+42.4$/$+41.9$/$+44.1$/$+46.5$ & $+49.6$/$+48.5$/$+49.7$/$+54.8$ \\
\bottomrule
\end{tabular}
\end{table}

\section{CPU vs.\ GPU Efficiency Comparison}
\label{sec:app-gpu}

Table~\ref{tab:app-gpu-compare} compares single-threaded CPU \method{} against GPU baselines on an NVIDIA RTX 5060 Ti (16\,GB, CUDA 12.8, FP32; MATH SDPA for TimesFM 2.5) on the 28-config LTSF suite (context 3,072). Even on GPU, single-request TimesFM 2.5 takes \textbf{454.8\,ms} ($6.81\times$ slower than CPU \method{}) and 182.7\,ms under micro-batching; GPU Chronos-2 takes 28.4\,ms ($2.35\times$ of CPU \method{}) while consuming 1,567\,MiB host RSS + 473\,MiB VRAM ($27.4\times$ host RAM + GPU). At saturated B=32 on 5060 Ti, Chronos-2 and TimesFM 2.5 reach 157.6 and 45.2 win/s (522.5 and 90.5 on RTX 4090) with 1.35--3.20\,GiB reserved VRAM (up to 8.42\,GiB on long GIFT-Eval).

\begin{table}[!htb]
\centering\scriptsize
\caption{Latency and memory: CPU \method{} vs.\ GPU baselines on RTX 5060 Ti (context 3,072; B=32$^\dagger$ uses physical groups 1--4).}
\label{tab:app-gpu-compare}
\setlength{\tabcolsep}{2.4pt}
\begin{tabular}{llrrrr}
\toprule
Model & Device & B=1 (ms) & B=32$^\dagger$ & RSS (MiB) & VRAM \\
\midrule
\textbf{\method{} (2.4K)} & \textbf{CPU (1T)} & \textbf{66.8} & \textbf{--} & \textbf{57.2} & \textbf{0} \\
Super-Linear (2.5M) & 5060 Ti & 15.4 & 6.6 & 1,535.1 & 28.1 \\
Chronos-2-s (28M) & 5060 Ti & 16.3 & 7.5 & 1,566.4 & 120.9 \\
Chronos-2 (120M) & 5060 Ti & 28.4 & 14.8 & 1,567.0 & 473.2 \\
TimesFM 2.5 (200M) & 5060 Ti & 454.8 & 182.7 & 2,381.1 & 930.2 \\
\bottomrule
\end{tabular}
\end{table}

\end{document}